%% file: main.tex
\documentclass[11pt,letterpaper]{article}
\usepackage[margin=1in]{geometry}
\usepackage[T1]{fontenc}
\usepackage[utf8]{inputenc}
\usepackage{lmodern,microtype}
\usepackage{amsmath,amssymb,amsthm,bm}
\usepackage{graphicx,float,caption,subcaption}
\usepackage{placeins}
\usepackage{booktabs,makecell,multirow,threeparttable,array,tabularx}
\usepackage{chngcntr,enumitem}
\usepackage[authoryear,round]{natbib}
\usepackage{xurl}
\usepackage[hidelinks]{hyperref}
\hypersetup{
  pdftitle={Physics-Guided Spatiotemporal Dynamics and Representation Alignment for Interpretable Airport Delay Prediction in Open Aviation Networks},
  pdfauthor={Chi Li, Ziying Cai, Xuhe Zhang, Haowen Jiang, Ruitian Yang, Jianfeng Mao}
}
\newcommand{\PODRA}{PODRA}
\newcommand{\R}{\mathbb{R}}
\newtheorem{proposition}{Proposition}
\theoremstyle{remark}
\newtheorem{remark}{Remark}
\newcommand{\email}[1]{\href{mailto:#1}{\nolinkurl{#1}}}

\begin{document}
\begin{center}
{\LARGE\bfseries Physics-Guided Spatiotemporal Dynamics and Representation Alignment for Interpretable Airport Delay Prediction in Open Aviation Networks\par}
\vspace{1.0em}
{\large Chi Li\textsuperscript{1}, Ziying Cai\textsuperscript{2},
Xuhe Zhang\textsuperscript{3}, Haowen Jiang\textsuperscript{2},
Ruitian Yang\textsuperscript{4}, and Jianfeng Mao\textsuperscript{1,*}\par}
\vspace{0.65em}
{\small
\textsuperscript{1}School of Data Science, The Chinese University of Hong Kong, Shenzhen 518172, China\par
\textsuperscript{2}School of Engineering, The Hong Kong University of Science and Technology, Clear Water Bay, Kowloon, Hong Kong\par
\textsuperscript{3}Applied Mathematics and Computational Science, University of Pennsylvania, Philadelphia, PA 19104, USA\par
\textsuperscript{4}Department of Biostatistics, University of California, Los Angeles, Los Angeles, CA 90095, USA\par
\vspace{0.45em}
Chi Li: \email{chili@polyu.edu.hk}\quad
Ziying Cai: \email{zcaiax@connect.ust.hk}\par
Xuhe Zhang: \email{xuhe1117@sas.upenn.edu}\quad
Haowen Jiang: \email{hjiangbn@connect.ust.hk}\par
Ruitian Yang: \email{lucasyang@g.ucla.edu}\quad
\textsuperscript{*}Corresponding author: \email{jfmao@cuhk.edu.cn}\par}
\end{center}
\input{sections/abstract}
\input{sections/introduction_literature}
\input{sections/methods}
\input{sections/experiments_discussion}

\nocite{eliasof2024temporal}
\bibliographystyle{plainnat}
\bibliography{reference}

\clearpage
\input{sections/appendices}
\end{document}

%% file: sections/abstract.tex
\begin{abstract}
Network state forecasting can inform network optimization by anticipating congestion, disruption propagation, and hub exposure in interconnected operations. We focus on airport delay prediction as a representative network forecasting problem, where flight activity, local operating conditions, and influences beyond the observed network jointly shape future delays. Recent hybrid forecasting approaches combine physical dynamics with deep learning, yet unifying heterogeneous representation alignment, information fusion, and predictive contribution analysis remains a challenge. We propose \PODRA\ (Physics-Guided Open-System Dynamics and Representation Alignment), a dual-branch framework for multi-step arrival and departure delay forecasting from joint historical flow--delay observations. Its structured branch couples arrival and departure flows and delays in an open-system reaction--diffusion--advection model, representing geographic exchange, bidirectional route-topology transport, local change, and external influences. In parallel, a patch-based spatiotemporal Transformer learns temporal and airport-level dependencies from the same observation history. A timestep-wise objective promotes within-branch continuity and aligns latent states and first differences across branches before dynamic gated fusion combines their information for prediction. We characterize exact temporal scale coherence under non-collinearity and bound adjacent-step scale variation under approximate alignment. Across arrival and departure delay forecasts on the China and U.S. datasets, \PODRA\ reduces mean absolute error relative to the strongest baseline for each task by 3.0\%--6.7\% at three steps and 3.4\%--5.9\% at twelve steps. Multilevel interpretability analyses connect component effects, representation agreement and stability, fusion weights, and cooperative game-theoretic Shapley contributions to explain how the combined forecast is formed. Experiments on parameter sensitivity, missing observations, and computational efficiency assess forecasting resilience and the accuracy--cost balance. The framework links network forecasts to interpretable system evolution, providing delay profiles that can support network operations and recovery decisions.%
\end{abstract}

\noindent\textbf{Keywords.} airport delay prediction; open aviation networks; physics-guided spatiotemporal dynamics; representation alignment; Shapley attribution

%% file: sections/introduction_literature.tex
\section{Introduction}\label{sec:intro}
Forecasts of evolving network states inform resource allocation, service coordination, and disruption management in transportation, logistics, and energy networks by anticipating operating pressure and the spread of local changes. Multi-step network forecasting uses historical node states to predict network states at multiple future steps \citep{dong2025causally}. Recent research increasingly combines physical modeling and data-driven learning for network forecasting, bringing structured state evolution together with flexible representation learning \citep{karniadakis2021physics,airphynet,tian2025air}. However, a unified framework that connects representation alignment, information fusion, and predictive contribution analysis remains underdeveloped. We consider airport delay prediction as a representative network forecasting problem, with direct relevance to managing service reliability across aviation networks. Aircraft rotations, crew and passenger connections, shared airport resources, and airspace interactions allow a local disruption to affect subsequent arrivals and departures elsewhere \citep{li2026hypergraph}. Delays consume schedule buffers, interrupt connections, and complicate recovery decisions. Their spatial distribution also matters because disruptions with similar total delay can expose different hubs and route corridors, creating different intervention priorities \citep{diffevidence,li2021graphsignal,li2024flight}. Multi-step arrival and departure delay forecasts provide airport-specific delay profiles that can support earlier assessment of disruption exposure and inform network decisions on capacity allocation and disruption recovery.

Mathematical and statistical models connect airport delay to system performance and network propagation \citep{zhang2010macroscopic,diffevidence,infra}. Reaction--diffusion models organize local change and exchange between locations, while graph formulations extend such operators to irregular transportation networks \citep{bellocchi2020reaction,choi2023gread,eliasof2024feature}. Their interpretable evolution equations provide a basis for relating congestion at one location to activity elsewhere. However, prescribed states and boundaries capture only part of the heterogeneous influences on an open aviation network. In recent years, graph-based deep learning and temporal Transformers have learned nonlinear dependencies from operating histories, including long-range and patch-based patterns \citep{li2018diffusion,nie2023time}. Aviation models incorporate coupled attention, dynamic interactions, and multisource inputs \citep{li2024fast,chen2026stdignn,zhu2026airportstgcn}, while purely data-driven latent states offer limited interpretability of internal propagation and external pressures.

Combining explicit dynamics with learned representations brings structured state evolution and flexible prediction into the same model. Physics-informed learning introduces scientific knowledge through equations, constraints, and objective terms \citep{karniadakis2021physics}. Traffic applications use macroscopic relations for state estimation and graph imputation \citep{shi2021physics,xue2024nmfdgnn}. In aviation, the physics-informed graph attention Transformer (PIGAT) incorporates queueing-theoretic partial differential equation (PDE) information in its prediction objective \citep{xu2024pigat}. Output-level PDE residuals constrain predicted states; cross-branch fusion additionally requires an explicit multi-step dynamical representation whose trajectory can be compared with the learned sequence.

Physics-guided architectures make this interaction explicit by assigning dynamics and statistical learning to separate model components. AirPhyNet embeds transport dynamics in air-quality forecasting, while Air-Dual ODE combines a boundary-aware dynamical branch with a data-driven neural ordinary differential equation (ODE) and aligns their trajectories before graph fusion \citep{airphynet,tian2025air}. However, alignment based on temporal proximity does not explicitly match local state changes, and branch-level predictive contributions remain difficult to distinguish after fusion. This raises the question of how to align dynamical and statistical representations before fusion and interpret their predictive roles afterward.

For airport delay forecasting, this question has three connected aspects. First, traffic activity and delay require coupled dynamics. Airports with similar current delay can face different subsequent conditions when arrival and departure activity differs, and the selected airport network continually interacts with operations beyond its observation boundary. A joint state should allow activity in one channel to affect delay evolution while distinguishing network diffusion, route transport, airport-local reaction, and open-system effects. Second, branch-specific transformations describe the same airport and forecast step. Alignment should make their states and temporal variations comparable before dynamic fusion. Third, understanding the combined forecast requires evidence on component effects, representation agreement and stability, local fusion allocation, and branch contributions to the prediction.

We propose \PODRA\ (Physics-Guided Open-System Dynamics and Representation Alignment) for multi-step arrival and departure delay forecasting from joint historical flow--delay observations. Its structured branch couples flow and delay through open-system reaction--diffusion--advection dynamics, while a patch-based spatiotemporal Transformer (PST) learns temporal and airport-level dependencies from multivariate patches. Within-branch continuity and cross-branch level and first-difference alignment match branch states and their changes at each airport and forecast step before dynamic gated fusion. The paper makes three contributions.

\begin{enumerate}[leftmargin=2em]
    \item \textbf{Coupled flow--delay dynamics for open aviation networks.} We model arrival and departure flows and delays as a joint internal state governed by geographic diffusion, bidirectional route-topology transport, airport-local reaction, and open-system correction. Graph channel mixing and weather-conditioned local reaction connect traffic activity to delay evolution.
    \item \textbf{Continuity and cross-branch alignment before fusion.} We couple within-branch continuity with cross-branch state and first-difference alignment before dynamic fusion. Under nonzero and non-collinearity conditions, exact state and increment matching enforces a common positive scale across each airport trajectory, and the finite-error bound quantifies scale variation under approximate matching (Proposition~\ref{prop:temporal-scale-coherence}).
    \item \textbf{Multilevel interpretation of the combined forecast.} Ablation, canonical correlation analysis (CCA), Monte Carlo diagnostics, and gate analysis measure component effects, representation agreement and stability, and fusion allocation. Cooperative game-theoretic Shapley analysis measures the predictive contributions of complete structured and PST branches through coalition value functions. China and U.S. experiments connect these views to predictive performance.
\end{enumerate}

Sections~\ref{sec:literature}--\ref{sec:preliminaries} review related work and formulate the problem. Sections~\ref{sec:method}--\ref{sec:conclusion} present \PODRA, evaluate its forecasts, and discuss future directions.

\section{Related literature}\label{sec:literature}
\subsection{Spatiotemporal forecasting in transportation networks}
Transportation forecasting models temporal evolution and dependence among spatially distributed entities. Related computational approaches encode demand interactions through tensor factorization \citep{bi2022atlas} and adapt neural architectures for electricity forecasting \citep{yang2025iaas}. In transportation, the diffusion convolutional recurrent neural network (DCRNN) couples graph diffusion with recurrence; the spatiotemporal graph convolutional network (STGCN) combines graph and temporal convolutions \citep{li2018diffusion,yu2018spatio}. Graph WaveNet and the adaptive graph convolutional recurrent network (AGCRN) learn adaptive relationships alongside information supplied by the network structure \citep{wu2019graph,bai2020adaptive}. More recent models represent interactions across variables and time with fully connected spatiotemporal graphs, trend--seasonality decomposition, and patch-based spatial management \citep{wang2024fully,cao2025spatiotemporal,fang2025patchstg}. HyperD further aligns periodic and residual views of traffic representations through a dual-view objective \citep{shao2026hyperd}. Patch-based temporal learning supplies the architectural starting point for the PST branch in \PODRA, which adds airport-level attention and a shared multi-step latent projection.

Recent transportation research examines prediction under difficult operating conditions, including sparse observations \citep{chen2025hankel}. \citet{mo2025diffirm} combine diffusion-based environment augmentation with invariant risk minimization to address distribution shift in graph prediction. \citet{li2025multimodal} share features across transport modes through graph-guided fusion for simultaneous demand imputation and forecasting. \citet{dong2025causally} combine physical topology, learned causal relationships, and exogenous information in a multigraph predictor with conformal uncertainty quantification.

\subsection{Airport delay propagation and prediction}
Airport delay studies distinguish local delay magnitude from network propagation. Macroscopic and multivariate models connect delay at individual airports to system performance \citep{zhang2010macroscopic,singledelay}, and network propagation models describe the accumulation of secondary delays \citep{diffevidence}. \citet{li2021graphsignal} show that the spatial distribution of airport delays provides information beyond aggregate delay and differs across disruption types. \citet{li2024flight} review delay propagation models, data, and prediction. Recent structural work identifies global and regional propagation patterns and gateway airports, connecting network position to disruption exposure \citep{blanco2026globaldelay}.

Learning approaches capture increasingly rich airport and flight dependencies. Attention-based graph-to-sequence models and evolving graph networks support prediction across airports \citep{bao2021graph,cai2021deep}; recurrent and graph models provide alternative combinations of temporal and network information \citep{sun2022designing}. Propagation learning and coupled attention represent interactions across space and time \citep{wu2023spatiotemporal,li2024fast}. Recent aviation models use dynamic spatial--temporal interaction, historical-delay graph structure, Transformer temporal encoding, and weather or multisource inputs \citep{chen2026stdignn,zhu2026airportstgcn}. Ground-service sequences and weather conditions complement network information by describing airport-local activity and operating conditions \citep{yang2023departure,weather}.

\subsection{Physics-informed learning in transportation}
Physics-informed learning incorporates scientific knowledge through equations, constraints, model structure, and training objectives \citep{karniadakis2021physics}. In transportation, macroscopic traffic relations provide a link between observed data and state evolution. Physics-informed deep learning uses this link for traffic state estimation \citep{huang2020physics,shi2021physics}, while physics-informed graph models incorporate network relationships into the estimation problem \citep{yuan2022physics}. The network macroscopic fundamental diagram-informed graph neural network (NMFD-GNN) imposes aggregate traffic relations during state imputation \citep{xue2024nmfdgnn}. PIGAT combines graph attention, temporal Transformer blocks, and a dynamic graph generator with queueing-theoretic PDE information in its objective for air-traffic state prediction \citep{xu2024pigat}. These studies use aggregate traffic constraints and equation-based regularization to guide learning.

\subsection{Representation fusion and contribution attribution}
Multimodal learning studies how to combine information across modalities at the input, representation, or prediction level \citep{baltrusaitis2018multimodal,gat2021multimodal}. In transportation, graph-guided feature fusion can transfer information across demand modes \citep{li2025multimodal}. Recent patch and dual-view forecasting models also show that representations generated from different temporal organizations can be related explicitly \citep{fang2025patchstg,shao2026hyperd}. A physics-guided forecaster presents a related problem even when both branches use the same observations: one branch evolves a specified state equation, whereas the other learns temporal features. The correspondence needed for fusion therefore concerns how each branch represents the same entity and forecast step.

Shapley methods evaluate contributions after combination through marginal changes in a specified value function over model or feature coalitions \citep{lundberg2017unified,rozemberczki2022shapley}, and recent work extends this perspective to interactions among modalities \citep{wenderoth2025intershap}.

\subsection{Physics-guided dynamical learning for physical and open systems}
Neural ODEs parameterize state derivatives and integrate trajectories numerically \citep{solver}, providing an architectural basis for graph differential models on irregular domains. Graph neural reaction--diffusion networks (GREAD) combine reaction and diffusion \citep{choi2023gread}; feature transportation adds an advection operator \citep{eliasof2024feature}; and related work studies the temporal domain of differential-equation-inspired graph networks \citep{eliasof2024temporal}. Advection-augmented convolution extends this organization of local change and transport to spatial fields \citep{zakariaei2024advection}. The higher-order spatiotemporal physics-incorporated graph neural network (HSPGNN) embeds graph and temporal differential operators in its architecture \citep{liang2024hspgnn}. These methods motivate explicit operators as building blocks for learned dynamics.

Open systems additionally require a representation of influences beyond the modeled state. Air-Dual ODE addresses this issue for air quality through a boundary-aware diffusion--advection equation and a data-driven neural ODE \citep{tian2025air}. Its decaying temporal contrastive objective aligns representations using temporal proximity before graph fusion. \PODRA\ extends this principle to coupled aviation flow--delay dynamics with open-system correction, three-component alignment, dynamic fusion, and multilevel contribution analysis. Appendix~\ref{sec:supp-literature}, Table~\ref{tab:supp-literature-comparison}, compares representative models.

%% file: sections/methods.tex
\section{Preliminaries and problem formulation}\label{sec:preliminaries}
\subsection{Continuous dynamics as a modeling language}
Many physical and transportation systems can be represented by a state field $u(\bm r,t)$ at spatial position $\bm r$ and time $t$. A general reaction--advection--diffusion equation takes the form
\begin{equation}\label{eq:general-rad}
\begin{aligned}
\frac{\partial u}{\partial t}
={}&\underbrace{\nabla\!\cdot\!\left(D\nabla u\right)}_{\text{diffusion}}
-\underbrace{\nabla\!\cdot\!\left(\bm v u\right)}_{\text{directed transport}}\\
&+\underbrace{R(u,\bm c)}_{\text{local reaction}}
+\underbrace{s(u,t)}_{\text{source--sink}}.
\end{aligned}
\end{equation}
Here $D$ is a diffusion coefficient or tensor, $\bm v$ is a transport velocity, and $\nabla$ denotes spatial differentiation. The functions $R$ and $s$ describe local reaction under contextual variables $\bm c$ and exchange with external processes, respectively. Together, these operators organize local change and network propagation.

Traffic models use differential equations and network-level relations to connect movement, accumulation, speed, and congestion \citep{johari2021macroscopic,ctseqtraffic}. At the network scale, \citet{bellocchi2020reaction} reproduce large-scale urban congestion through diffusion of link speeds and nonlinear local reaction, motivating a compact description of local change and propagation.

\subsection{Observed network and internal state}\label{sec:network-state}
Let $\mathcal G=(\mathcal V,\mathcal E)$ denote the observed airport network, with airport set $\mathcal V$, connection set $\mathcal E$, and $N=|\mathcal V|$. For a state $X(t)\in\R^{N\times C}$ with $C$ channels, a graph counterpart of Equation~\eqref{eq:general-rad} is
\begin{equation}\label{eq:general-graph-dynamics}
\begin{aligned}
\dot X(t)={}&\mathcal D(X(t);G_D)+\mathcal A(X(t);G_{OD},G_{DO})\\
&+\mathcal R(X(t),W(t))+\mathcal O(X(t),t),
\end{aligned}
\end{equation}
where $\dot X=\mathrm dX/\mathrm dt$ and $W(t)$ collects contextual covariates. The operators $\mathcal D$, $\mathcal A$, $\mathcal R$, and $\mathcal O$ represent geographical diffusion, bidirectional route-topology transport, local reaction, and open-system correction. Their graph inputs are distance topology $G_D$ and forward/reverse route topologies $G_{OD},G_{DO}$. Spectral graph filters and Chebyshev polynomials approximate graph differential operators \citep{chebnet}; learned reaction--diffusion and advection--diffusion--reaction networks extend these roles to irregular domains \citep{choi2023gread,eliasof2024feature}. The selected airports define the observation boundary. For flights with both endpoints inside this boundary, departures minus arrivals over an interval equal the change in the number of those flights that have departed but have yet to arrive. Flights to and from external airports add boundary flows to the observed totals. This flow balance motivates the open-system treatment, alongside unobserved operating decisions and environmental processes that affect delay accumulation and dissipation.

For airport $i$ at time $t$, define the internal flow--delay state
\begin{equation}\label{eq:state}
X_{i,t}=\left[d^a_{i,t},d^d_{i,t},q^a_{i,t},q^d_{i,t}\right]^\top\in\R^4,
\end{equation}
where $d^a$ and $d^d$ are arrival and departure delay, and $q^a$ and $q^d$ are arrival and departure flow. Stacking $X_{i,t}^{\top}$ as rows gives $X_t\in\R^{N\times4}$. Weather and other auxiliary observations available at the forecast origin are denoted by $W_t$. Cross-channel graph transformations and local reaction functions couple flow and delay within the joint state, which supplies the dynamical context for predicting arrival and departure delays.

\subsection{Problem definition}\label{sec:problem}
Given $L$ observed time steps, the task is to predict arrival and departure delays at every airport over the next $H$ steps. At forecast origin $t_0$, the information set is
\begin{equation}\label{eq:history}
\mathcal H_{t_0}=\left\{X_{t_0-L+1:t_0},W_{t_0-L+1:t_0},\mathcal G\right\}.
\end{equation}
Sequence indices count sampling steps of duration $\Delta t$. Let $\mathcal F_\theta$ denote the complete forecasting model with learned parameters $\theta$. Its target and prediction are
\begin{equation}\label{eq:target}
Y^d_{1:H}=\left[d^a_{t_0+1:t_0+H},d^d_{t_0+1:t_0+H}\right],\qquad
\widehat Y^d_{1:H}=\mathcal F_\theta(\mathcal H_{t_0}).
\end{equation}
Both $Y^d_{1:H}$ and $\widehat Y^d_{1:H}$ have shape $H\times N\times2$ for one sample; superscript $d$ identifies delay targets. A binary mask $M_{\mathrm{obs}}$ marks observed targets. Forecasting combines structured and learned trajectories through matched airport and forecast indices. Table~\ref{tab:supp-notation} collects the notation, and Section~\ref{sec:supp-notation} provides supporting derivations.

\section{Methodology}\label{sec:method}
Sections~\ref{subsec:overview}--\ref{subsec:data-driven} introduce PODRA and its two branches. Sections~\ref{subsec:alignment}--\ref{subsec:shapley} develop alignment, fusion, decoding, training, and branch-level attribution.

\subsection{Overview}\label{subsec:overview}
\begin{figure}[htbp]
    \centering
    \includegraphics[width=\textwidth]{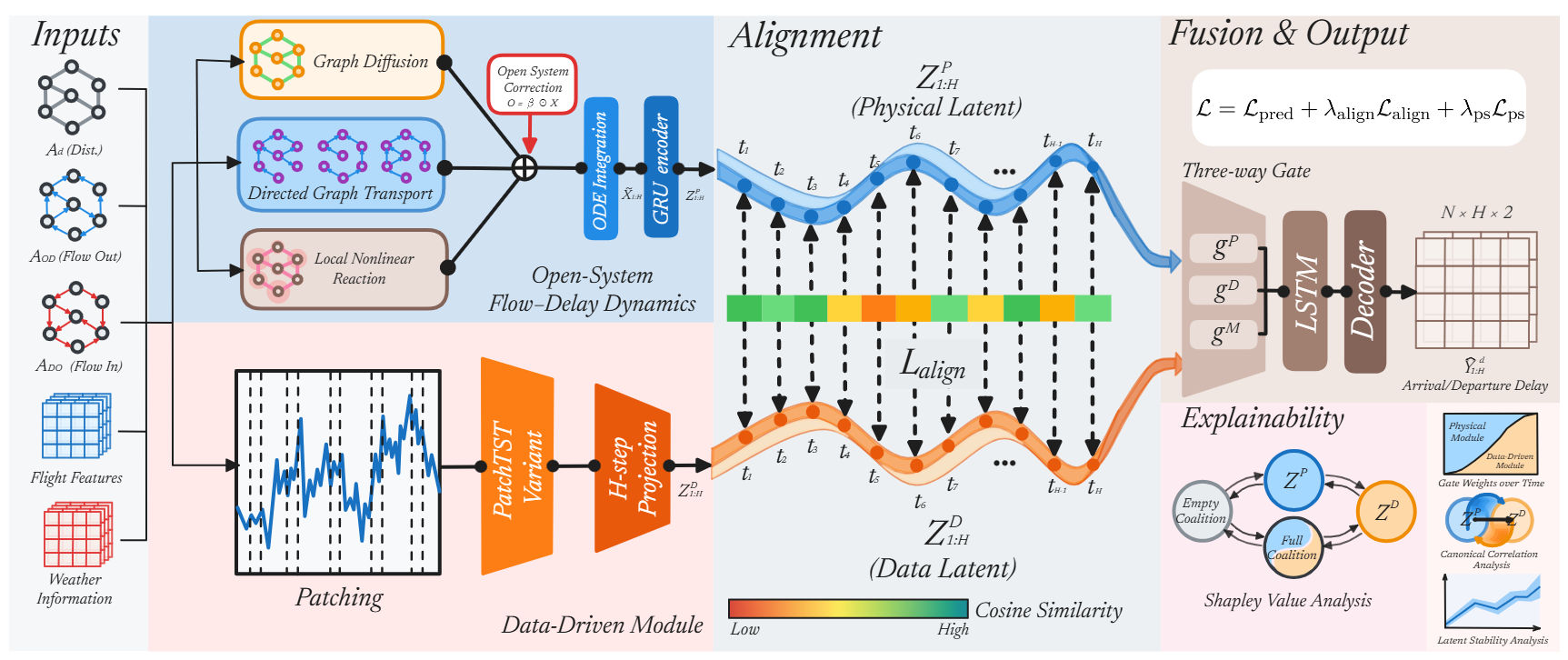}
    \caption{PODRA overview. Flight, weather, and airport-network inputs enter a structured flow--delay dynamics branch and a patch-based spatiotemporal Transformer (PST) data-driven branch. The two branches produce forecast-step representations that are aligned before three-way gated fusion, temporal aggregation, and arrival/departure delay decoding. Gate weights, canonical correlation, latent stability, and branch-level Shapley analysis characterize fusion allocation, representation agreement and stability, and branch contributions.}
    \label{fig:framework}
\end{figure}

\PODRA\ couples structured dynamics with learned temporal dependence (Figure~\ref{fig:framework}). Starting from the last observed four-channel state, the physics-guided branch integrates the open-system equation and encodes its trajectory as $Z^P_{1:H}$; PST maps the historical window to $Z^D_{1:H}$. Both representations have dimension $d_z$ at each airport and forecast step. Within-branch continuity and cross-branch level and first-difference alignment precede dynamic gated fusion and temporal aggregation, producing $Z^F_{1:H}$ for delay prediction.

\subsection{Structured flow--delay dynamics}\label{subsec:structured}
\subsubsection{Coupled open-system dynamics and graph operators}
Distance graph $G_D$ defines geographical diffusion neighborhoods; route graphs $G_{OD}$ and $G_{DO}$ organize flight connections. Separate graph operations learn spatial responses, with channel mixing coupling traffic activity and delay.

In dimensionless coordinate $u$, the structured branch parameterizes Equation~\eqref{eq:general-graph-dynamics} with parameters $\theta_D,\theta_A,\theta_R,\theta_O$ and node- and channel-specific correction coefficients $\beta(u)$:
\begin{equation}\label{eq:unified_dynamics}
\begin{aligned}
\frac{\mathrm dX(u)}{\mathrm du}
={}&\underbrace{\mathcal D_{\theta_D}(X(u);G_D)}_{\text{graph diffusion}}
+\underbrace{\mathcal A_{\theta_A}(X(u);G_{OD},G_{DO})}_{\text{bidirectional route transport}}\\
&+\underbrace{\mathcal R_{\theta_R}(X(u),W_{t_0})}_{\text{local reaction}}
+\underbrace{\mathcal O_{\theta_O}(X(u),\beta(u))}_{\text{open-system correction}}.
\end{aligned}
\end{equation}
Reaction--diffusion--advection combines spatial exchange, route connectivity, and airport-local change with open-system correction. Graph-filter matrices mix the four channels, and local reaction conditions each derivative on the joint airport state, coupling flow and delay. All operators act on standardized training states.

For the rescaled, degree-normalized distance-graph Laplacian $\widetilde L_D$, the polynomial part of the Chebyshev filter is
\begin{equation}\label{eq:diffusion}
\mathcal C_D(X;G_D)=\sum_{k=0}^{K_D-1}T_k(\widetilde L_D)X\Theta^D_k.
\end{equation}
Here $T_k$ is the degree-$k$ Chebyshev polynomial, $K_D$ the term count, and $\Theta^D_k\in\R^{4\times4}$ a learned channel-mixing matrix. On distance-graph neighborhoods, the diffusion operator $\mathcal D_{\theta_D}(X;G_D)$ applies learned channelwise scaling to $\mathcal C_D(X;G_D)$, coupling flow and delay through these matrices.

The route-topology term applies a shared Chebyshev filter separately to outgoing and incoming flight connections and averages their responses,
\begin{equation}\label{eq:transport}
\mathcal A_{\theta_A}(X;G_{OD},G_{DO})=\tfrac12\left[\mathcal C_A(X;G_{OD})+\mathcal C_A(X;G_{DO})\right].
\end{equation}
On each orientation's edge set, $\widetilde L_G$ is the rescaled graph Laplacian with symmetric degree normalization. The polynomial part of $\mathcal C_A$ is $\sum_{k=0}^{K_A-1}T_k(\widetilde L_G)X\Theta^A_k$, with $K_A$ terms and shared matrices $\Theta^A_k\in\R^{4\times4}$. The average thus captures bidirectional route connectivity alongside geographical exchange.

\subsubsection{Weather-conditioned local reaction and open-system correction}
For airport $i$, let $\bm w_{i,t_0}$ collect its weather features from $W_{t_0}$. Suppressing the coordinate argument $u$ of the state components, define the local feature vector and reaction as
\begin{equation}\label{eq:reaction}
\begin{aligned}
\boldsymbol{\xi}_i(u)&=\left[d_i^a,d_i^d,q_i^a,q_i^d,\bm w_{i,t_0},d_i^ad_i^d\right]^\top,\\
\mathcal R_i(u)&=\left[
R^a(\boldsymbol{\xi}_i),R^d(\boldsymbol{\xi}_i),R^{q,a}(\boldsymbol{\xi}_i),R^{q,d}(\boldsymbol{\xi}_i)
\right]^\top\in\R^4.
\end{aligned}
\end{equation}
The scalar functions $R^a,R^d,R^{q,a},R^{q,d}$ produce arrival-delay, departure-delay, arrival-flow, and departure-flow derivatives. Their parameters $\theta_R$ are shared across airports. Stacking $\mathcal R_i$ over airports yields $\mathcal R_{\theta_R}$.

The state-dependent correction is
\begin{equation}\label{eq:open-correction}
\mathcal O_i(u)=\beta_i(u)\odot X_i(u),\qquad
\beta_i(u)=\max\{\widetilde\beta_i(u),\beta_{\min}\}.
\end{equation}
Here $\widetilde\beta_i(u)\in\R^4$ is a learned state-dependent coefficient vector, parameterized by $\theta_O$; the maximum and product $\odot$ act elementwise. The lower bound is $\beta_{\min}$. Stacking $\mathcal O_i$ yields $\mathcal O_{\theta_O}$, which adjusts the standardized state for processes beyond the observed graph and local feature map.

\subsubsection{Continuous-time integration and structured representation}
Let $F^P_{\theta_{\mathrm{dyn}}}$ denote the sum of the four terms in Equation~\eqref{eq:unified_dynamics}, with $\theta_{\mathrm{dyn}}=\{\theta_D,\theta_A,\theta_R,\theta_O\}$ and graph/weather inputs held fixed. This vector field specifies state derivatives; $\mathcal F_\theta$ in Equation~\eqref{eq:target} maps observations to forecasts. Omitting batch indices, integration from $\widetilde X(0)=X_{t_0}$ gives
\begin{equation}\label{eq:physics-branch}
\begin{aligned}
\widetilde X(u_h)&=X_{t_0}+\int_0^{u_h}F^P_{\theta_{\mathrm{dyn}}}(\widetilde X(u))\,\mathrm du,\\
Z^P_{1:H}&=\operatorname{GRU}_{\theta_P}(\widetilde X_{1:H}).
\end{aligned}
\end{equation}
An adaptive Dormand--Prince method integrates over the dimensionless coordinate $u$, evaluated at $u_h=h/(H+1)$, $h=0,\ldots,H$. The sequence $\widetilde X_{1:H}=[\widetilde X(u_1),\ldots,\widetilde X(u_H)]$ corresponds to forecast steps $h=1,\ldots,H$ at $h\Delta t$ after the origin. An airport-wise gated recurrent unit (GRU), with parameters $\theta_P$, encodes these states. Numerical settings appear in Table~\ref{tab:supp-config}.

\subsection{Data-driven branch}\label{subsec:data-driven}
For a batch of $B$ samples, PST partitions each airport's $L$-step history into patches of length $\ell_p$ and stride $s_p$. Encoder $f_{\mathrm{enc},\theta_E}$ combines patch projection, positional encoding, and temporal self-attention. The horizon map $f_{\mathrm{hor},\theta_H}$ applies cross-airport self-attention and a shared prediction head to produce $H$ future representations:
\begin{equation}\label{eq:data-branch}
\begin{aligned}
Z^D_0&=f_{\mathrm{enc},\theta_E}(\mathcal H_{t_0})
\in\R^{B\times N\times d_z},\\
Z^D_{1:H}&=f_{\mathrm{hor},\theta_H}(Z^D_0)
\in\R^{H\times B\times N\times d_z}.
\end{aligned}
\end{equation}
Parameters $\theta_E$ and $\theta_H$ specify the history encoder and horizon map; both use the shared latent dimension $d_z$.

\subsection{Timestep-wise representation alignment}\label{subsec:alignment}
\begin{figure}[htbp]
    \centering
    \includegraphics[width=\textwidth]{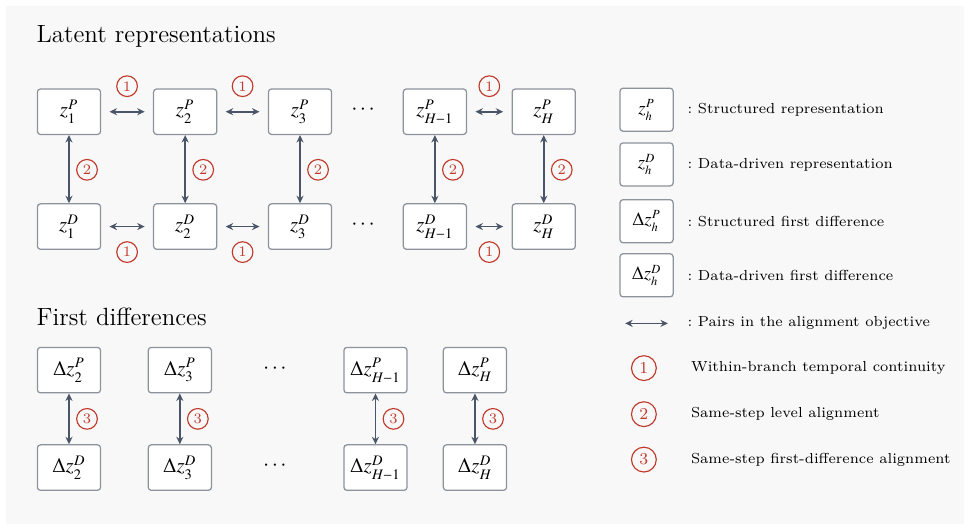}
    \caption{Timestep-wise alignment before fusion. Superscripts $P$ and $D$ denote structured and data-driven representations. Numbered arrows mark within-branch temporal continuity (1), same-step level alignment (2), and same-step first-difference alignment (3); batch and airport indices are omitted.}
    \label{fig:alignment}
\end{figure}

The branches learn separate coordinates for the same airport and forecast step. Figure~\ref{fig:alignment} identifies adjacent within-branch states, same-step cross-branch states, and same-step cross-branch first differences. Fix a sample and airport and let $z^r_h\in\R^{d_z}$ denote its state in branch $r\in\{P,D\}$ at step $h$. For branches $r,r'\in\{P,D\}$, the temporal probability of matching anchor $h$ to candidate $k$ is
\begin{equation}\label{eq:alignment-probability}
\pi^{rr'}_{hk}=\frac{\exp\!\big(\cos(z^r_h,z^{r'}_k)\big)}
{\sum_{\ell=1}^{H}\exp\!\big(\cos(z^r_h,z^{r'}_\ell)\big)}.
\end{equation}
For first differences $\Delta z^r_h=z^r_h-z^r_{h-1}$, the corresponding probability $\pi^{\Delta,rr'}_{hk}$ uses candidate steps $2,\ldots,H$. The cosine score is zero when either vector vanishes. With $\langle\cdot\rangle$ denoting the mean over samples and airports, the alignment objective is
\begin{equation}\label{eq:align}
\begin{aligned}
\mathcal L_{\mathrm{align}}&=\mathcal L_{\mathrm{cont}}+\mathcal L_{\mathrm{lvl}}+\mathcal L_{\Delta}\\
&=-\frac{0.1}{4H}\Big\langle
\sum_{h=1}^{H-1}\big(\log\pi^{PP}_{h,h+1}+\log\pi^{DD}_{h,h+1}\big)
+\sum_{h=1}^{H}\log\pi^{DP}_{hh}+\sum_{h=2}^{H}\log\pi^{\Delta,DP}_{hh}
\Big\rangle .
\end{aligned}
\end{equation}
The fixed factor $0.1$ rescales alignment relative to $\ell_1$ prediction throughout the $\lambda_{\mathrm{align}}$ sweep (Figure~\ref{fig:supp-param-sensitivity}(b)). The three sums favor adjacent within-branch pairs, same-step cross-branch states, and same-step cross-branch increments, respectively. Their common airport indices, latent dimension, and forecast grid allow the aligned states to enter the same gate.

State-only cosine matching permits a different positive rescaling at every forecast step. Such scale drift can change the horizon-shared gate weights and the sequence processed by the recurrent aggregator because both operate on the vectors at their learned magnitudes. First-difference matching links the scales through the trajectory geometry.

\FloatBarrier
\begin{proposition}[Temporal scale coherence]\label{prop:temporal-scale-coherence}
Fix a sample and airport, with $H\ge2$ and $d_z\ge2$. Assume that both branches have nonzero states and first differences and that each consecutive pair of structured states is linearly independent. Norms are Euclidean.

\textup{(a)} State matching, $\cos(z^D_h,z^P_h)=1$ for every $h$, allows arbitrary positive scales $z_h^D=\alpha_h z_h^P$. Under state matching, $\cos(\Delta z_h^D,\Delta z_h^P)=1$ for every $h\ge2$ if and only if a single $\alpha>0$ satisfies $z_h^D=\alpha z_h^P$ for all $h$.

\textup{(b)} Let $\alpha_h=\|z_h^D\|/\|z_h^P\|$ and $\kappa_h=\|Q_hz_{h-1}^P\|>0$, where $Q_h$ projects orthogonally onto $(\Delta z_h^P)^\perp$. For $h=2,\ldots,H$,
\[
\begin{aligned}
|\alpha_h-\alpha_{h-1}|\le\frac{1}{\kappa_h}\Big(&
\|\Delta z_h^D\|\sqrt{2[1-\cos(\Delta z_h^D,\Delta z_h^P)]}\\
&+\|z_h^D\|\sqrt{2[1-\cos(z_h^D,z_h^P)]}
+\|z_{h-1}^D\|\sqrt{2[1-\cos(z_{h-1}^D,z_{h-1}^P)]}\Big).
\end{aligned}
\]
\end{proposition}
\begin{remark}\label{rem:alignment-geometry}
The factor $\kappa_h=\|z_{h-1}^P\|\sin\angle(z_{h-1}^P,\Delta z_h^P)$ measures local noncollinearity. The temporal denominators penalize high similarity to competing steps, while within-branch continuity rewards agreement with the next state. With bounded representation norms and $\kappa_h$ bounded away from zero, smaller directional errors tighten the scale-variation bound. With finite $\lambda_{\mathrm{align}}$, Equation~\eqref{eq:total-loss} balances alignment and prediction accuracy, encouraging scale coherence while allowing deviations from $z_h^D=\alpha z_h^P$. The interior optimum in Figure~\ref{fig:supp-param-sensitivity}(b) reflects this trade-off; Figure~\ref{fig:main-cca} characterizes cross-branch agreement through canonical correlations.
\end{remark}
Appendix~\ref{sec:supp-scale-coherence} proves both parts and gives the residual form of the bound in Equation~\textup{(\ref{eq:compact-scale-drift})}.

\subsection{Fusion, decoding, and training}\label{subsec:fusion-training}
\subsubsection{Dynamic gated fusion, temporal aggregation, and decoder}
Dynamic gating allocates structured, data-driven, and mixed information at each airport and forecast step before temporal aggregation. The arrival and departure channel groups each have a three-way gate. For either group at sample $b$, airport $i$, and step $h$, the concatenated branch state $c_{bih}=[z^P_{bih};z^D_{bih}]$ enters the spatial gate
\begin{equation}\label{eq:three-way-gate}
\begin{aligned}
g_{bih}&=\operatorname{softmax}(\operatorname{MLP}_g(c_{bih})),\\
g_{bih}&=(g^P_{bih},g^D_{bih},g^M_{bih}),\\
\bar z_{bih}&=W_o\!\left[
g^P_{bih}W_Pz^P_{bih};g^D_{bih}W_Dz^D_{bih}\right]\\
&\quad+g^M_{bih}\operatorname{MLP}_M(c_{bih}).
\end{aligned}
\end{equation}
Here $g^P,g^D,g^M$ are nonnegative weights summing to one; $W_P,W_D,W_o$ are learned projections. The multilayer perceptrons (MLPs) $\operatorname{MLP}_g$ and $\operatorname{MLP}_M$ compute gate scores and mixed features. A long short-term memory (LSTM) network aggregates the fused sequence $\bar Z_{1:H}$, and a learned decoder maps it to delays:
\begin{equation}\label{eq:fusion-decoder}
\begin{aligned}
Z^F_{1:H}&=\operatorname{LSTM}_{\theta_F}(\bar Z_{1:H}),\\
\widehat Y^d_{1:H}&=\operatorname{Decoder}_{\theta_y}(Z^F_{1:H}).
\end{aligned}
\end{equation}
Parameters $\theta_F$ and $\theta_y$ belong to the LSTM and decoder, respectively. Concatenated group outputs form $\bar Z_{1:H}$, and the two groups' mean gate weights form the reported $H\times B\times N\times3$ array. The structured and data-driven paths project their respective branch states, while the mixed path transforms their concatenation.

\subsubsection{Training objective}
The scalar training objective $\mathcal L$ combines masked delay prediction loss $\mathcal L_{\mathrm{pred}}$, alignment loss $\mathcal L_{\mathrm{align}}$, and patch structural loss $\mathcal L_{\mathrm{ps}}$:
\begin{equation}\label{eq:total-loss}
\mathcal{L}=\mathcal{L}_{\mathrm{pred}}
+\lambda_{\mathrm{align}}\mathcal{L}_{\mathrm{align}}
+\lambda_{\mathrm{ps}}\mathcal{L}_{\mathrm{ps}}.
\end{equation}
The nonnegative weights $\lambda_{\mathrm{align}}$ and $\lambda_{\mathrm{ps}}$ balance representation correspondence and patch structure against prediction error. Loss $\mathcal L_{\mathrm{pred}}$ averages absolute errors over valid delay targets, while $\mathcal L_{\mathrm{ps}}$ compares patch means and distributions. Appendix~\ref{sec:supp-alignment-losses}, Equations~\textup{(\ref{eq:supp-patch-loss})}--\textup{(\ref{eq:supp-pred-loss})}, gives both definitions.

\subsection{Branch-level Shapley attribution}\label{subsec:shapley}
In the cooperative game, let $\mathcal P=\{P,D\}$ denote the branch players and $S\subseteq\mathcal P$ a coalition: $\varnothing$, $\{P\}$, $\{D\}$, or $\{P,D\}$. For nonempty $S$, absent representations are zeroed before the trained fusion and decoder, whose parameters remain fixed. Let $f_S$ denote this prediction mapping and write $\mathcal H=\mathcal H_{t_0}$. The global and local coalition values are
\begin{equation}\label{eq:shapley-value-function}
\begin{aligned}
v_{\mathrm{global}}(S)&=I\!\left(f_S(\mathcal H);Y^d\right),\\
v_{\mathrm{local}}(S)&=-\operatorname{MAE}_{\mathrm{masked}}\!\left(f_S(\mathcal H),Y^d\right).
\end{aligned}
\end{equation}
Here $I$ denotes mutual information (MI), and $\operatorname{MAE}_{\mathrm{masked}}$ is mean absolute error (MAE) over valid targets. Both $Y^d$ and $f_S(\mathcal H)$ contain arrival/departure delays across the forecast horizon. Global MI measures dependence across an analysis set; local error evaluates selected disruption cases. For either value function $v$, the branch contributions are
\begin{equation}\label{eq:two-player-shapley}
\begin{aligned}
\phi_P&=\tfrac12[v(\{P\})-v(\varnothing)]+\tfrac12[v(\{P,D\})-v(\{D\})],\\
\phi_D&=\tfrac12[v(\{D\})-v(\varnothing)]+\tfrac12[v(\{P,D\})-v(\{P\})].
\end{aligned}
\end{equation}
The identity $\phi_P+\phi_D=v(\{P,D\})-v(\varnothing)$ allocates the full coalition's value relative to the empty reference. Global MI uses $v_{\mathrm{global}}(\varnothing)=0$; local accuracy evaluates a zero prediction with the same error criterion. Appendix~\ref{subsec:supp-shapley} gives coalition definitions and expanded attribution formulas.

%% file: sections/experiments_discussion.tex
\section{Experiments and results}\label{sec:experiments}
\subsection{Data, task, and comparison design}
We evaluate \PODRA\ on the China and U.S. airport datasets of \citet{li2024fast}. The networks contain 50 and 70 airports, respectively, and both use a 30-minute sampling interval. Observations comprise arrival delay, departure delay, arrival flow, and departure flow, together with available weather covariates. From the history ending at forecast origin $t_0$, the model predicts arrival and departure delays over the next $H=12$ steps. We report results aggregated over the first 3, 6, and 12 forecast steps (1.5, 3, and 6 hours), respectively.

Eleven baselines represent four forecasting approaches. Historical average (HA) and vector autoregression (VAR) provide statistical benchmarks. LSTM and PatchTST \citep{nie2023time} model temporal dependence, while STGCN \citep{yu2018spatio}, Graph WaveNet \citep{wu2019graph}, the spatiotemporal propagation network (STPN) \citep{wu2023spatiotemporal}, and the fully connected spatiotemporal graph neural network (FC-STGNN) \citep{wang2024fully} capture graph-based spatiotemporal interactions. The physics-encoded recurrent convolutional neural network (PeRCNN) \citep{rao2023percnn}, HSPGNN \citep{liang2024hspgnn}, and Air-Dual ODE \citep{tian2025air} represent structured or physics-guided learning. This comparison examines the value of combining explicit dynamics, learned representations, and alignment before fusion.

We fit standardization parameters on the training split and evaluate forecasts with a valid-target mask. We assess prediction quality using MAE and root mean squared error (RMSE) in minutes and the dimensionless coefficient of determination $R^2$. Appendix~\ref{sec:supp-protocol} provides the parameter settings in Table~\ref{tab:supp-config} and the metric definitions.

\subsection{Overall delay forecasting}

\PODRA\ achieves the lowest MAE and RMSE across all 12 combinations of network, delay target, and forecast horizon (Tables~\ref{tab:china-results} and~\ref{tab:us-results}). It also attains the highest $R^2$ in each setting, sharing the lead with STPN for U.S. departure delay at 6 steps ($0.292$). The strongest MAE comparator changes with the network and the time span of its observed history.

\begin{table}[htbp]
\centering
\caption{China delay results by forecast step}
\label{tab:china-results}
\scriptsize
\resizebox{\textwidth}{!}{%
\begin{tabular}{llccc|ccc|ccc}
\toprule
& & \multicolumn{3}{c|}{\makecell{3 steps\\(1.5 h)}} & \multicolumn{3}{c|}{\makecell{6 steps\\(3 h)}} & \multicolumn{3}{c}{\makecell{12 steps\\(6 h)}}\\
& Method & MAE & RMSE & $R^2$ & MAE & RMSE & $R^2$ & MAE & RMSE & $R^2$\\
\midrule
\multirow{12}{*}{Arrival delay}
& HA & 10.720&13.123&0.095&10.720&13.123&0.095&10.720&13.123&0.095\\
& VAR & 8.970&11.372&0.320&9.339&11.750&0.274&9.816&12.244&0.212\\
& LSTM & 9.047&11.574&0.295&9.456&12.023&0.240&10.218&12.783&0.140\\
& STGCN & 8.474&10.838&0.382&9.065&11.590&0.293&9.685&12.083&0.232\\
& Graph WaveNet & 9.279&11.765&0.272&9.476&11.999&0.243&9.895&12.410&0.190\\
& STPN & 8.454&10.861&0.380&8.708&11.436&0.312&9.618&12.050&0.236\\
& PatchTST & 7.551&10.182&0.455&7.925&10.750&0.392&8.620&11.580&0.295\\
& PeRCNN & 7.903&10.308&0.441&8.709&11.154&0.346&9.668&12.061&0.235\\
& HSPGNN & 8.191&10.639&0.405&9.019&11.448&0.311&9.912&12.389&0.192\\
& FC-STGNN & 7.718&10.233&0.449&8.012&10.530&0.417&8.638&11.177&0.343\\
& Air-Dual ODE & 7.252&10.122&0.461&7.882&10.651&0.403&8.563&11.382&0.319\\
& \textbf{\PODRA} & \textbf{6.764}&\textbf{9.508}&\textbf{0.525}&\textbf{7.225}&\textbf{10.039}&\textbf{0.470}&\textbf{8.087}&\textbf{11.011}&\textbf{0.362}\\
\midrule
\multirow{12}{*}{Departure delay}
& HA & 10.441&12.929&0.144&10.441&12.929&0.144&10.441&12.929&0.144\\
& VAR & 8.927&11.376&0.336&9.250&11.709&0.297&9.675&12.164&0.241\\
& LSTM & 9.499&12.014&0.260&9.850&12.385&0.213&9.969&12.569&0.190\\
& STGCN & 9.017&11.495&0.322&9.203&11.716&0.296&9.513&12.068&0.253\\
& Graph WaveNet & 9.246&11.855&0.279&9.426&12.060&0.254&9.897&12.514&0.197\\
& STPN & 8.789&11.381&0.336&9.120&11.612&0.308&9.775&12.007&0.260\\
& PatchTST & 8.452&11.581&0.312&8.688&11.950&0.268&9.280&11.955&0.267\\
& PeRCNN & 8.800&11.275&0.348&9.159&11.619&0.308&9.701&12.210&0.235\\
& HSPGNN & 9.072&11.578&0.313&9.344&11.847&0.280&9.903&12.478&0.201\\
& FC-STGNN & 8.368&11.052&0.374&8.578&11.292&0.346&8.901&11.803&0.286\\
& Air-Dual ODE & 8.329&11.454&0.327&8.759&11.822&0.283&9.187&12.150&0.243\\
& \textbf{\PODRA} & \textbf{7.909}&\textbf{10.979}&\textbf{0.382}&\textbf{8.203}&\textbf{11.284}&\textbf{0.347}&\textbf{8.599}&\textbf{11.727}&\textbf{0.295}\\
\bottomrule
\end{tabular}}
\end{table}

\begin{table}[htbp]
\centering
\caption{U.S. delay results by forecast step}
\label{tab:us-results}
\scriptsize
\resizebox{\textwidth}{!}{%
\begin{tabular}{llccc|ccc|ccc}
\toprule
& & \multicolumn{3}{c|}{\makecell{3 steps\\(1.5 h)}} & \multicolumn{3}{c|}{\makecell{6 steps\\(3 h)}} & \multicolumn{3}{c}{\makecell{12 steps\\(6 h)}}\\
& Method & MAE & RMSE & $R^2$ & MAE & RMSE & $R^2$ & MAE & RMSE & $R^2$\\
\midrule
\multirow{12}{*}{Arrival delay}
& HA & 9.089&11.847&0.040&9.089&11.847&0.040&9.089&11.847&0.040\\
& VAR & 7.795&10.468&0.251&8.123&10.824&0.199&8.479&11.237&0.136\\
& LSTM & 7.979&10.751&0.209&8.354&11.153&0.149&8.681&11.500&0.095\\
& STGCN & 7.784&10.509&0.244&7.928&10.630&0.227&8.157&10.878&0.191\\
& Graph WaveNet & 7.771&10.458&0.252&7.860&10.563&0.237&8.085&10.819&0.200\\
& STPN & 7.202&9.806&0.342&7.502&10.159&0.294&7.780&10.552&0.239\\
& PatchTST & 7.255&9.821&0.340&7.486&10.053&0.309&7.823&10.424&0.257\\
& PeRCNN & 7.329&9.983&0.318&7.671&10.375&0.264&8.015&10.791&0.204\\
& HSPGNN & 8.227&10.982&0.175&8.304&11.034&0.167&8.492&11.184&0.145\\
& FC-STGNN & 7.462&10.479&0.249&7.840&10.559&0.237&8.253&10.967&0.177\\
& Air-Dual ODE & 7.452&10.052&0.309&7.827&10.428&0.256&8.180&10.799&0.202\\
& \textbf{\PODRA} & \textbf{6.989}&\textbf{9.583}&\textbf{0.372}&\textbf{7.171}&\textbf{9.817}&\textbf{0.341}&\textbf{7.453}&\textbf{10.178}&\textbf{0.291}\\
\midrule
\multirow{12}{*}{Departure delay}
& HA & 6.519&8.632&0.069&6.519&8.632&0.069&6.519&8.632&0.069\\
& VAR & 5.560&7.655&0.268&5.816&7.924&0.216&6.165&8.303&0.139\\
& LSTM & 5.509&7.846&0.230&5.798&8.195&0.161&6.115&8.616&0.072\\
& STGCN & 5.391&7.605&0.277&5.540&7.692&0.261&5.856&7.998&0.200\\
& Graph WaveNet & 5.437&7.624&0.273&5.507&7.701&0.259&5.705&7.862&0.228\\
& STPN & 5.217&7.430&0.310&5.320&7.528&0.292&5.512&7.713&0.257\\
& PatchTST & 5.280&7.551&0.287&5.553&7.784&0.243&5.828&8.051&0.190\\
& PeRCNN & 5.306&7.564&0.285&5.441&7.705&0.258&5.668&7.948&0.211\\
& HSPGNN & 5.985&8.074&0.185&6.151&8.159&0.168&6.482&8.383&0.122\\
& FC-STGNN & 5.485&7.917&0.216&5.859&8.262&0.147&6.237&8.895&0.011\\
& Air-Dual ODE & 5.481&7.882&0.223&5.755&8.155&0.169&6.020&8.482&0.101\\
& \textbf{\PODRA} & \textbf{5.006}&\textbf{7.425}&\textbf{0.311}&\textbf{5.090}&\textbf{7.527}&\textbf{0.292}&\textbf{5.189}&\textbf{7.659}&\textbf{0.267}\\
\bottomrule
\end{tabular}}
\end{table}

On the China network, the models observe 18 hours of history ($L=36$) across 50 airports. Air-Dual ODE is closest to \PODRA\ for arrivals at every horizon and for departures at 3 steps. FC-STGNN is closest for departures at 6 and 12 steps. These rankings favor methods that propagate a dynamical state or represent dependencies across the full network. From 3 to 12 steps, \PODRA's arrival MAE increases from 6.764 to 8.087 min and its departure MAE from 7.909 to 8.599 min. At 12 steps it reduces MAE by 0.476 and 0.302 min relative to the strongest arrival and departure comparators, respectively.

On the U.S. network, a 6-hour history ($L=12$) covers 70 airports. STPN is the nearest MAE comparator in five of the six task--horizon pairs, and PatchTST is nearest for 6-step arrivals. Here localized propagation and recent temporal patterns provide stronger benchmarks than Air-Dual ODE. At 12 steps, \PODRA\ reduces arrival and departure MAE by 0.327 and 0.323 min relative to STPN. Alignment and gating give the same model access to both network propagation and patch-based temporal information as their relative predictive value changes across these settings.

\subsection{Computational efficiency}

\begin{figure}[htbp]
    \centering
    \includegraphics[width=\textwidth]{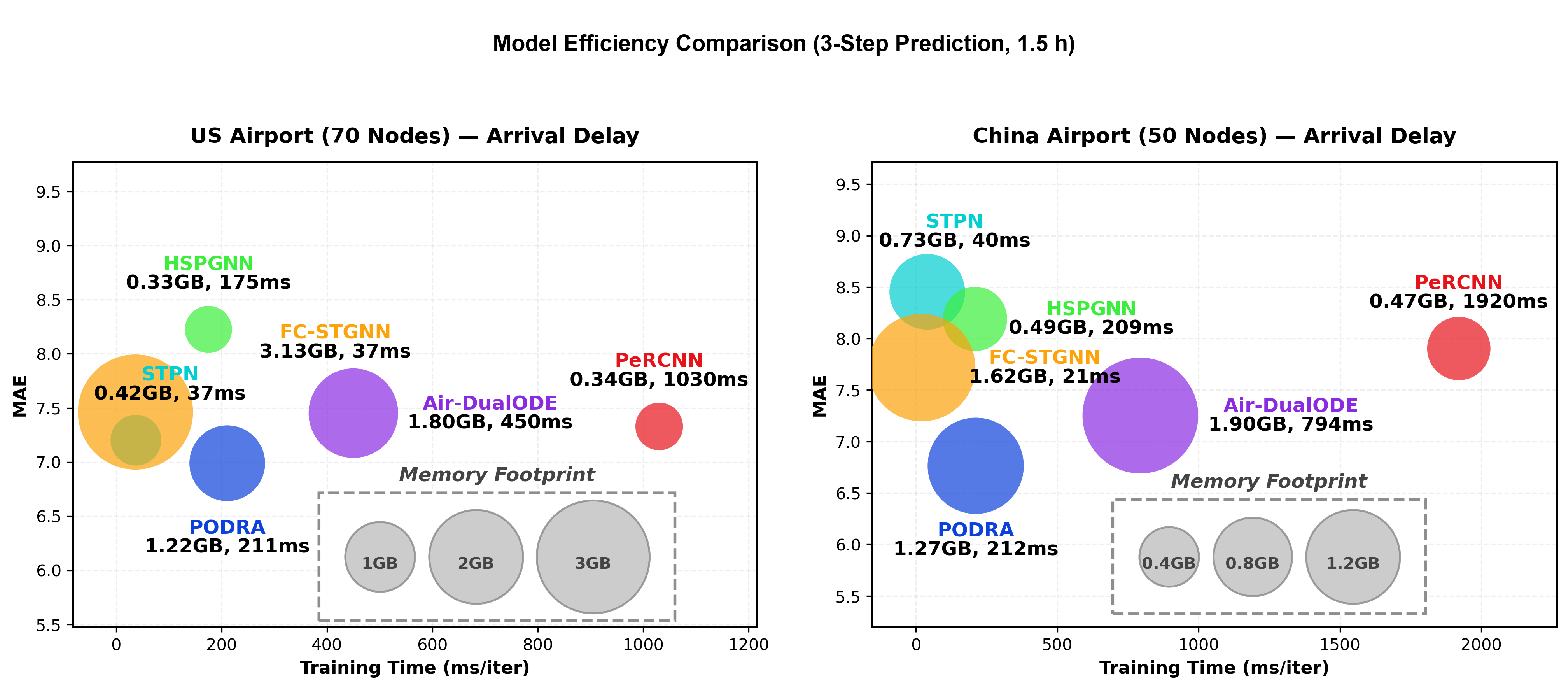}
\caption{Accuracy and computational cost for 3-step (1.5 h) forecasts on the U.S. network (left) and China network (right). The axes show training time per iteration (ms) and arrival delay MAE (min). Bubble area represents graphics processing unit (GPU) memory in gigabytes (GB). }
    \label{fig:efficiency}
\end{figure}

\PODRA\ combines lower arrival delay error with shorter training iterations than Air-Dual ODE and PeRCNN on both networks (Figure~\ref{fig:efficiency}). Lighter graph predictors provide a comparison for the computational cost of combining dynamics and fusion.

On the U.S. network, \PODRA\ achieves 6.989 min arrival MAE at 211 ms per iteration using 1.22 gigabytes (GB) of graphics processing unit (GPU) memory. STPN and FC-STGNN train faster, while PeRCNN uses less memory and takes more time. On the China network, an iteration takes 212 ms for \PODRA, 794 ms for Air-Dual ODE, and 1,920 ms for PeRCNN, placing \PODRA\ between lightweight graph predictors and these structured comparators in training cost.

\paragraph{Computational scaling.}
For one sample with $C=4$ state channels and graph edge sets $\mathcal E_\nu$, $\nu\in\{D,OD,DO\}$, $K_{OD}=K_{DO}=K_A$, each sparse vector-field evaluation costs
\[
\mathrm{O}\!\left(\sum_{\nu\in\{D,OD,DO\}}K_\nu\bigl(|\mathcal E_\nu|C+NC^2\bigr)+N(c_R+C)\right),
\]
where $c_R$ is per-airport reaction cost. For $J=\max\{1,1+\lfloor(L-\ell_p)/s_p\rfloor\}$ patches and fixed layer counts, temporal and spatial attention cost $\mathrm{O}((NJ^2+N^2)d_{\mathrm{model}})$. Spatial attention acts once on $N$ airport tokens; the feedforward head's final projection produces all $H$ states at $\mathrm{O}(NH d_{\mathrm{ff}}d_z)$ cost. At fixed widths (Table~\ref{tab:supp-config}) and patch length, PST costs $\mathrm{O}(NJ^2+N^2+NH)$. GRU encoding, gated fusion, LSTM aggregation, and decoding add $\mathrm{O}(NH)$, while alignment-loss evaluation adds $\mathrm{O}(NH^2)$.

\subsection{Multilevel interpretability analysis}\label{sec:multilevel-interpretability}
We examine four aspects of interpretability, covering component effects, representation agreement and stability, fusion weights, and branch-level contributions. The main text presents CCA and Shapley results. Appendix~\ref{sec:supp-ablation} provides the full component ablation, while Section~\ref{sec:supp-attribution} gives the analysis definitions, Monte Carlo stability results, and gate diagnostics.

\subsubsection{Component effects and representation alignment}
\begin{figure}[htbp]
    \centering
    \begin{minipage}[t]{0.47\textwidth}
        \centering
        \includegraphics[width=\linewidth]{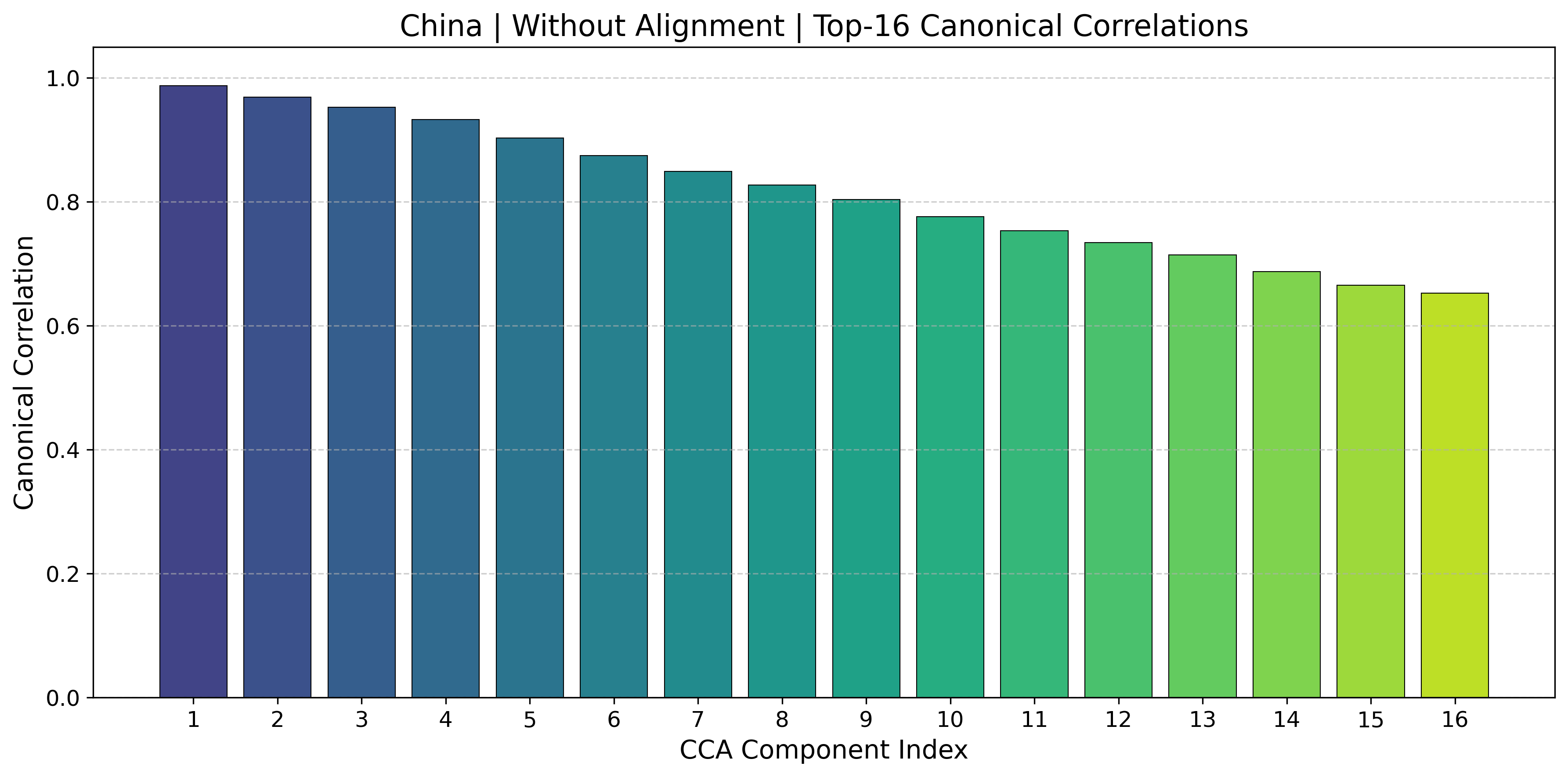}
        \smallskip\small (a) China, without alignment
    \end{minipage}\hfill
    \begin{minipage}[t]{0.47\textwidth}
        \centering
        \includegraphics[width=\linewidth]{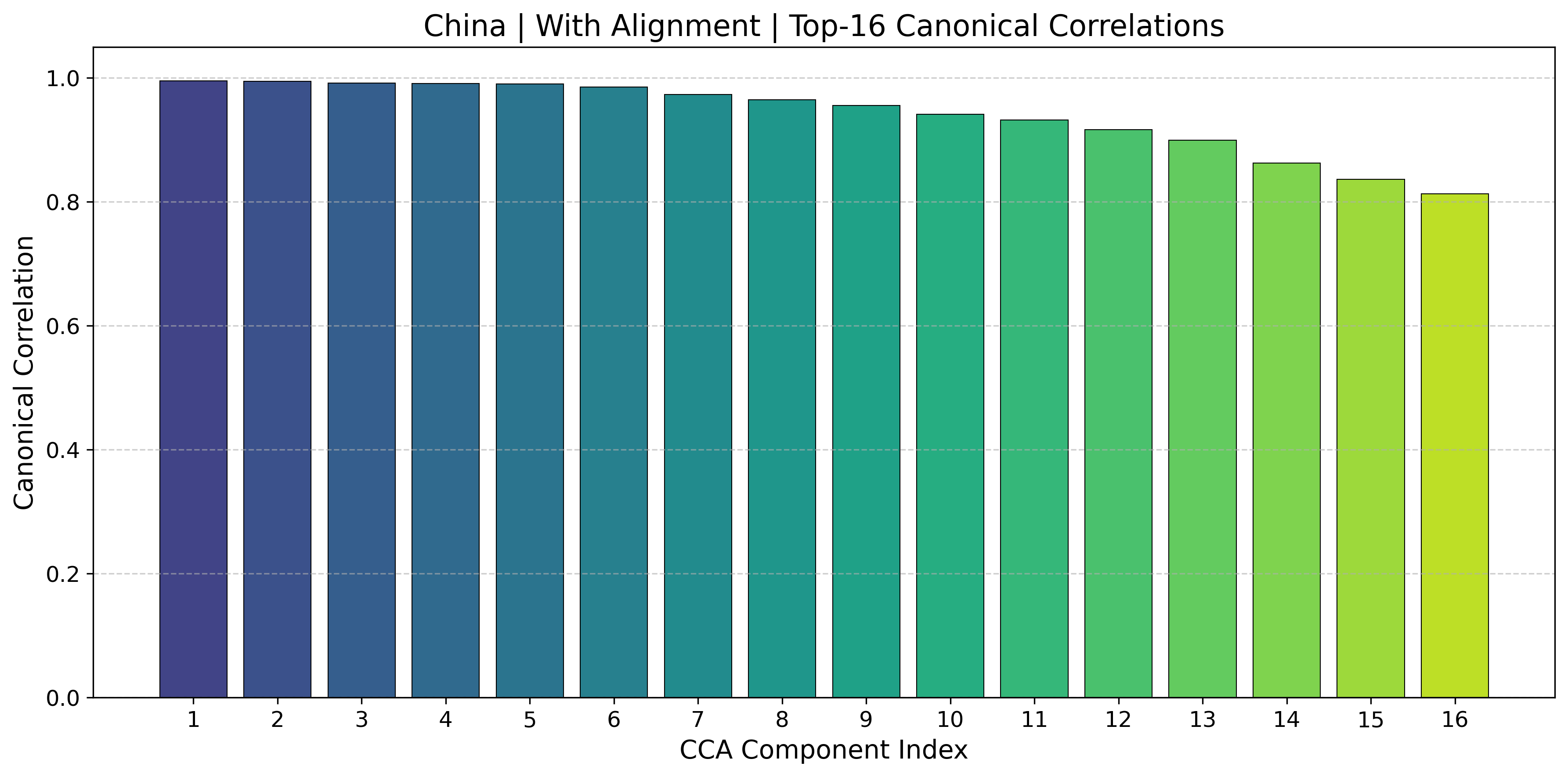}
        \smallskip\small (b) China, with alignment
    \end{minipage}

    \vspace{4mm}
    \begin{minipage}[t]{0.47\textwidth}
        \centering
        \includegraphics[width=\linewidth]{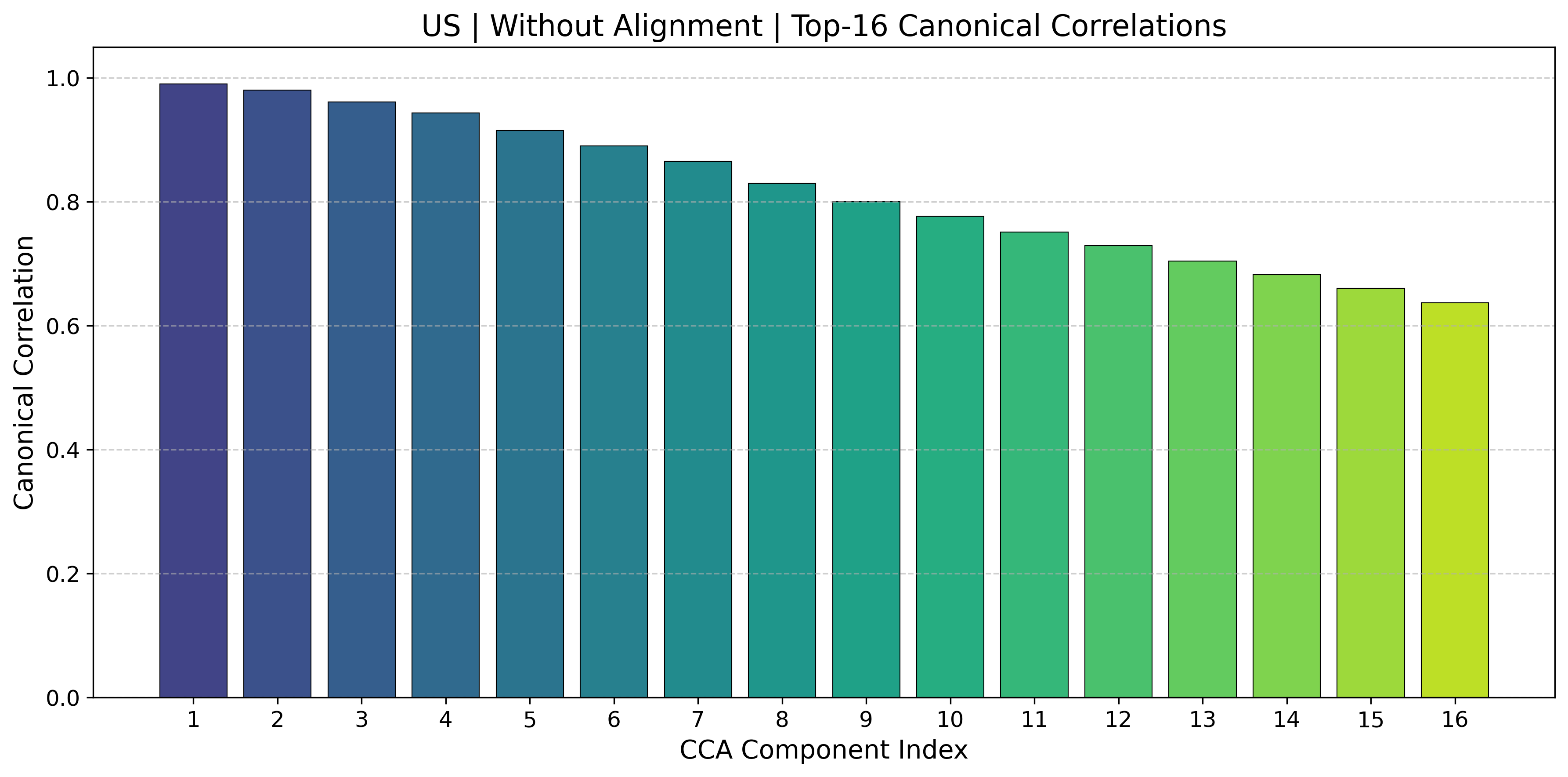}
        \smallskip\small (c) U.S., without alignment
    \end{minipage}\hfill
    \begin{minipage}[t]{0.47\textwidth}
        \centering
        \includegraphics[width=\linewidth]{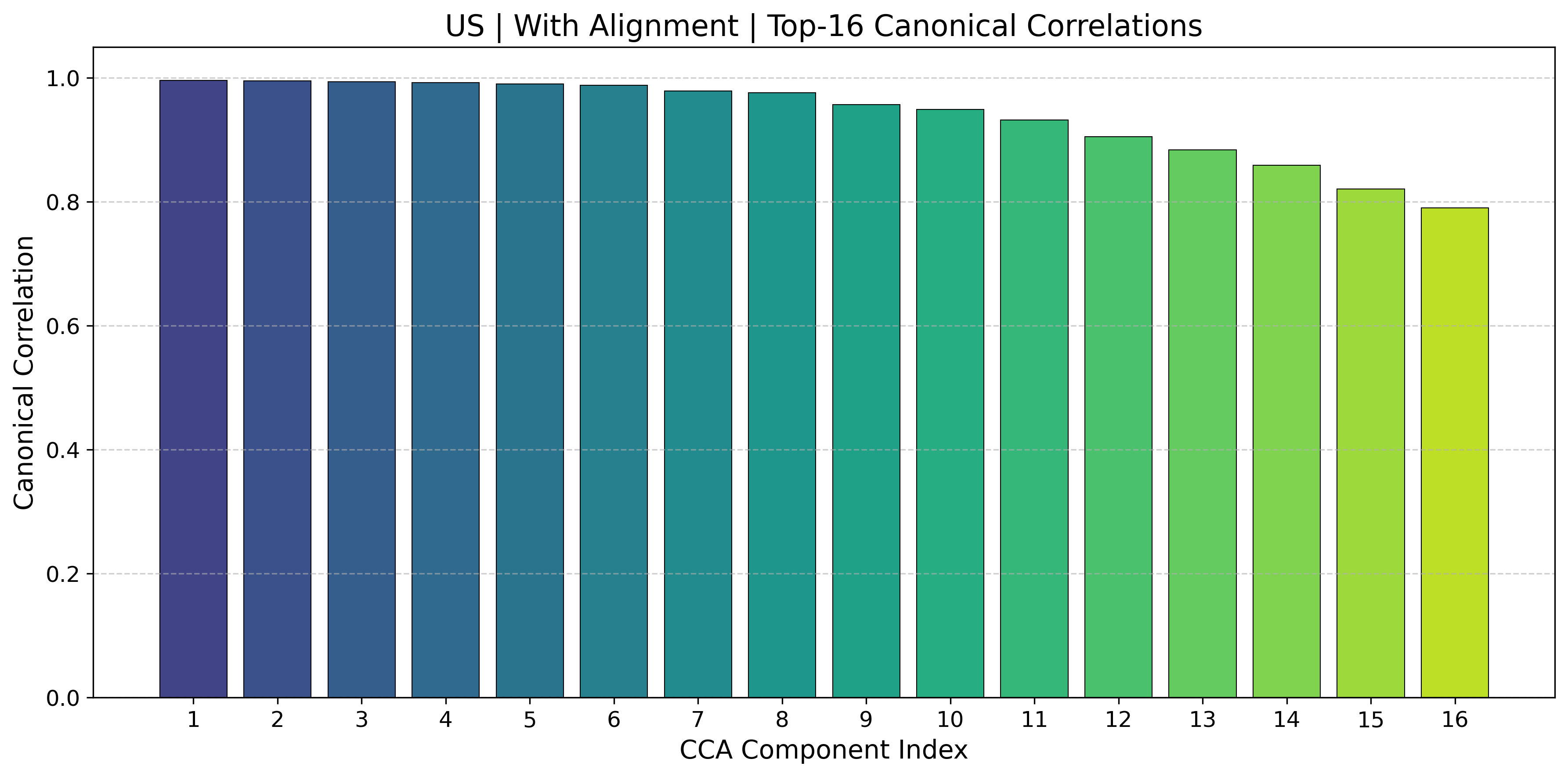}
        \smallskip\small (d) U.S., with alignment
    \end{minipage}
    \caption{The 16 largest mean canonical correlations between structured and data-driven representations, with and without alignment, for China and the U.S. Higher values indicate stronger correspondence between paired latent directions.}
    \label{fig:main-cca}
\end{figure}

The ablation study (Appendix~\ref{sec:supp-ablation}, Figure~\ref{fig:supp-ablation}) removes the open-system correction, either branch, alignment, or the patch structural term and compares all three metrics across networks and horizons. To examine how alignment affects the representations underlying these forecasts, Figure~\ref{fig:main-cca} compares the 16 largest mean canonical correlations on each network. With alignment, high canonical correlations extend across more latent components in both datasets, indicating broader correspondence before fusion. Appendix~\ref{sec:supp-alignment-diagnostics} defines CCA and reports Monte Carlo dropout analysis of the stability of individual and fused representations under stochastic perturbations (Figure~\ref{fig:supp-mc-panels}).

\subsubsection{Fusion behavior and branch attribution}
The gate diagnostics in Appendix~\ref{subsec:supp-gate}, Figure~\ref{fig:supp-gate-panels}, show how fusion weights vary over the forecast horizon. The structured path carries its largest weight at short horizons. By six hours its weight falls to about 0.23 in China and 0.21 in the U.S. without alignment, compared with about 0.38 and 0.45 with alignment. At longer horizons, the gate allocates more weight to the mixed path that combines the two branch states.

Shapley analysis provides a cooperative game-theoretic attribution of the joint forecast (Table~\ref{tab:main-shapley}). The global game measures mutual information with the two delay targets. The local game uses negative MAE and measures error reductions from the empty coalition's zero forecast in extreme delay cases. Both use the two-player formulation in Section~\ref{subsec:shapley}.

\begin{table}[htbp]
\centering
\caption{Branch contributions for the two delay targets. Panel (a) scales interaction $I_{\mathrm{int}}$ by joint mutual information $v_{\mathrm{global}}(\{P,D\})$. Panel (b) scales it by the sum of standalone error reductions in extreme delay cases (Appendix~\ref{subsec:supp-shapley}).}
\label{tab:main-shapley}
\scriptsize
\begin{tabular}{lcccc}
\toprule
\multicolumn{5}{l}{\textbf{(a) Global information attribution}}\\
Configuration & \shortstack{Structured\\share (\%)} & \shortstack{Data-driven\\share (\%)} & \shortstack{Normalized\\interaction} & $v(\{P,D\})$\\
\midrule
China with alignment & 42.4 & 57.6 & $-0.163\pm0.011$ & $0.595\pm0.007$\\
China without alignment & 48.7 & 51.3 & $-0.158\pm0.017$ & $0.584\pm0.007$\\
U.S. with alignment & 46.6 & 53.4 & $-0.198\pm0.018$ & $0.327\pm0.007$\\
U.S. without alignment & 52.7 & 47.3 & $-0.144\pm0.021$ & $0.337\pm0.004$\\
\midrule
\multicolumn{5}{l}{\textbf{(b) Local attribution for extreme delay cases}}\\
Configuration & \shortstack{Structured\\share (\%)} & \shortstack{Data-driven\\share (\%)} & \shortstack{Normalized\\interaction} & \shortstack{Relative error-reduction\\efficiency (\%)}\\
\midrule
China with alignment & 40.5 & 59.5 & $-0.199\pm0.071$ & 80.1\\
China without alignment & 46.4 & 53.6 & $-0.229\pm0.063$ & 77.1\\
\bottomrule
\end{tabular}
\end{table}

With alignment, the structured and data-driven branches account for 42.4\% and 57.6\% of the global share in China, and 46.6\% and 53.4\% in the U.S. The data-driven share increases with alignment, and the structured branch retains a substantial contribution on both networks. In China's extreme delay cases, the corresponding shares are 40.5\% and 59.5\%.

Across the reported configurations, normalized interaction ranges from $-0.229$ to $-0.144$. The joint gain exceeds each standalone gain but falls below their sum, indicating overlap between branches that use the same history $\mathcal H_{t_0}$ to predict the same delay targets. In the local game, each gain is measured relative to the zero forecast. Alignment raises relative error-reduction efficiency from 77.1\% to 80.1\%, so the two branches retain a larger fraction of their summed standalone improvements when combined. Appendix~\ref{subsec:supp-shapley} defines the coalitions, normalized interaction, and efficiency measure.

\subsection{Case studies and sensitivity analysis}\label{sec:case-studies}
\begin{figure}[htbp]
  \centering
  \includegraphics[width=0.80\textwidth]{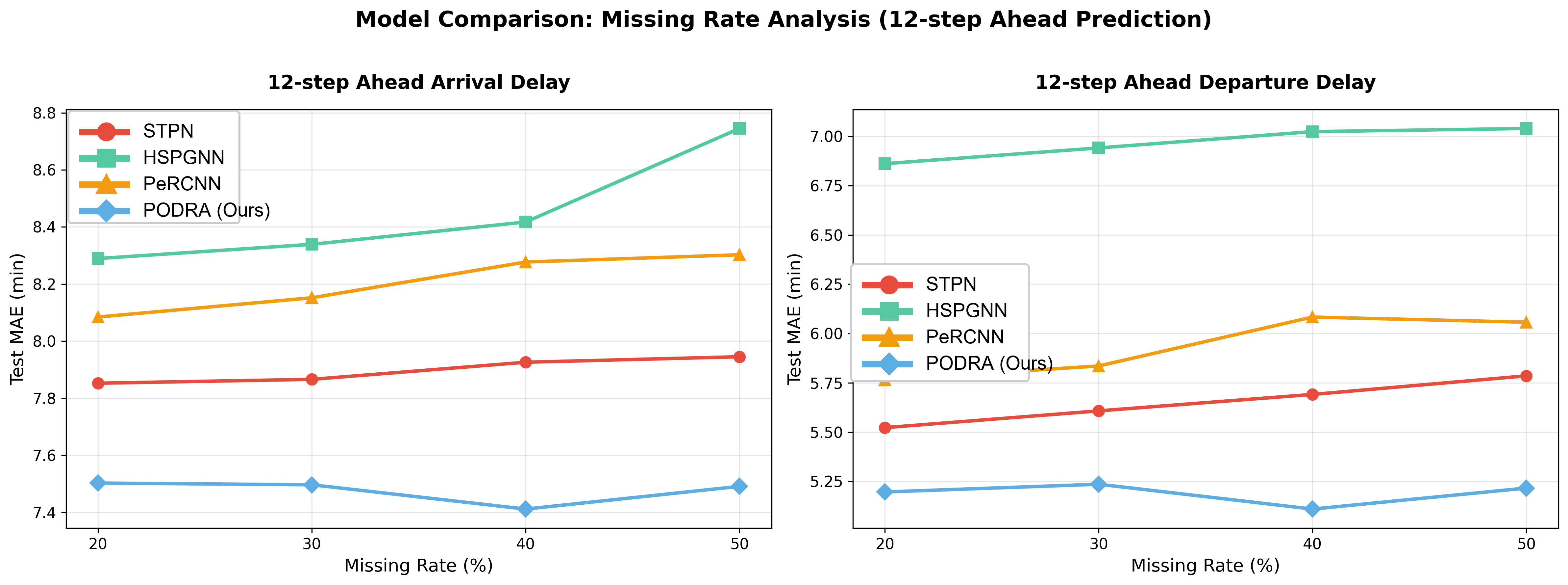}
  \caption{Arrival and departure delay MAE at 12 forecast steps (6 h) on the U.S. airport network under missing rates of 20\%--50\%. }
  \label{fig:missing-rate}
\end{figure}

Figure~\ref{fig:missing-rate} examines six-hour forecasting resilience on the U.S. airport network as the share of missing observations increases from 20\% to 50\%. At 20\% missingness, arrival-delay MAE is 7.50 min for \PODRA, compared with 7.85 for STPN, 8.08 for PeRCNN, and 8.29 for HSPGNN. At 50\%, \PODRA\ attains 7.49 min for arrival delay and 5.22 min for departure delay, compared with 8.75 and 7.04 min for HSPGNN. Across these levels of data availability, \PODRA's arrival and departure errors vary little, and both remain below those of the three comparators.

Appendix~\ref{sec:supp-case-studies}, Figure~\ref{fig:supp-beta}, examines how unresolved boundary effects differ across airports, channels, and forecast origins. At Beijing Capital Airport (PEK), the departure-delay coefficient changes from negative to positive between two forecast origins. The sign change distinguishes a boundary correction that pulls this hub's delay toward the channel's training mean from one that amplifies the prevailing deviation. Appendix~\ref{sec:supp-sensitivity}, Figure~\ref{fig:supp-param-sensitivity}, complements these case studies with the effects of model configuration.

\FloatBarrier
\section{Conclusion}\label{sec:conclusion}
\PODRA\ couples open-system flow--delay dynamics with PST representations through continuity, state, and first-difference alignment before gated fusion. Under local non-collinearity, state and increment errors bound adjacent-step variation in relative trajectory scale. China and U.S. experiments show lower MAE and RMSE than all eleven baselines for both delay targets at 1.5, 3, and 6 hours. Ablations, representation and gate diagnostics, and cooperative game-theoretic attribution explain branch contributions. Case studies examine hub-level damping and amplification and forecasting under missing observations.

For network operations, the airport-by-horizon forecasts provide baseline delay profiles for comparing disruption scenarios. Together with schedules and capacity data, they could inform ground delay program (GDP) slot reviews and supply delay parameters to recovery optimization models. Branch attribution and boundary-response diagnostics explain the forecasts entering those assessments.

Future work can connect reaction and open-system responses to schedules, airport resources, and detailed weather observations; test scale-coherent alignment on road and rail networks with different topologies, operating regimes, and data availability; and couple probabilistic forecasts with simulation and optimization to assess how forecast uncertainty affects resource coordination and recovery decisions.

%% file: sections/appendices.tex
\appendix
\counterwithin{equation}{section}
\counterwithin{figure}{section}
\counterwithin{table}{section}

\section{Literature Positioning and Scope}
\label{sec:supp-literature}

Table~\ref{tab:supp-literature-comparison} compares representative models by state, physical structure, alignment, fusion, and branch attribution.

\begin{table}[htbp]
\centering
\caption{Comparison of PODRA with representative dynamical and hybrid learning models.}
\label{tab:supp-literature-comparison}
\scriptsize
\setlength{\tabcolsep}{2.5pt}
\renewcommand{\arraystretch}{1.16}
\begin{tabularx}{\textwidth}{@{}>{\raggedright\arraybackslash}p{0.15\textwidth}
>{\raggedright\arraybackslash}p{0.11\textwidth}
>{\raggedright\arraybackslash}p{0.115\textwidth}
>{\centering\arraybackslash}p{0.055\textwidth}
>{\raggedright\arraybackslash}p{0.105\textwidth}
>{\centering\arraybackslash}p{0.07\textwidth}
>{\centering\arraybackslash}p{0.07\textwidth}
>{\raggedright\arraybackslash}p{0.075\textwidth}
>{\raggedright\arraybackslash}X@{}}
\toprule
Study & System / state & Physical structure & Open term & Separate data branch
& Level align. & Change align. & Fusion & Branch attribution\\
\midrule
\citet{bellocchi2020reaction}
& Road link speeds & R--D & $\times$ & $\times$ & $\times$ & $\times$ & $\times$ & $\times$\\
Physics-informed traffic estimation \citep{huang2020physics,shi2021physics,yuan2022physics}
& Road traffic states & Traffic equations / priors & $\times$ & $\times$ & $\times$ & $\times$ & $\times$ & $\times$\\
GREAD \citep{choi2023gread}
& Graph node features & R--D & $\times$ & $\times$ & $\times$ & $\times$ & $\times$ & $\times$\\
ADR-GNN \citep{eliasof2024feature}
& Graph features / traffic states & A--D--R & $\times$ & $\times$ & $\times$ & $\times$ & $\times$ & $\times$\\
Air-Dual ODE \citep{tian2025air}
& Pollutant concentration & D--A & $\checkmark$ & $\checkmark$ Attention neural ODE
& $\checkmark$ & $\times$ & $\checkmark$ Graph fusion & $\times$\\
\textbf{\PODRA\ (this study)}
& Airport flows and delays & R--D--A & $\checkmark$ & $\checkmark$ PST
& $\checkmark$ & $\checkmark$ & $\checkmark$ Dynamic gate & $\checkmark$ Shapley\\
\bottomrule
\end{tabularx}
\par\smallskip
\begin{minipage}{\textwidth}
\scriptsize
\textit{Notes.} R, D, and A denote reaction, diffusion, and advection; GREAD means graph neural reaction--diffusion, ADR-GNN is the advection--diffusion--reaction graph neural network, ODE means ordinary differential equation, and PST means patch-based spatiotemporal Transformer.
The open term is an additional correction for unresolved open-system dynamics.
Alignment compares the separate structured and data-driven branches:
level alignment compares their latent states, and change alignment compares
first differences. A checkmark ($\checkmark$) and a cross ($\times$) indicate whether a mechanism is explicitly modeled in the formulation. Air-Dual ODE uses decaying temporal
contrastive alignment and graph fusion; \PODRA\ uses timestep-wise level and
first-difference alignment, together with within-branch continuity, before dynamic gated fusion. \PODRA\ forecasts the
two delay channels from joint historical flow--delay observations.
\end{minipage}
\end{table}

\section{Detailed Notation and Model Derivations}
\label{sec:supp-notation}

Table~\ref{tab:supp-notation} collects notation for the joint flow--delay state and the two delay targets.

\begin{table}[htbp]
\centering
\caption{Notation used throughout the PODRA manuscript and supplement.}
\label{tab:supp-notation}
\small
\begin{tabularx}{\textwidth}{@{}>{\raggedright\arraybackslash}p{0.25\textwidth}X@{}}
\toprule
\textbf{Symbol} & \textbf{Definition}\\
\midrule
$\mathcal{G}=(\mathcal{V},\mathcal{E})$ & Aviation network graph with airports and flight routes.\\
$N,L,H,B,C,d_z$ & Number of airports, history steps, forecast steps, batch samples, state channels, and latent coordinates.\\
$t_0,\Delta t,u_h$ & Discrete origin index, sampling interval, and dimensionless grid $u_h=h/(H+1)$.\\
$X_t\in\mathbb{R}^{N\times4}$ & Joint airport-level flow--delay state; its channels are $(d^a,d^d,q^a,q^d)$, while only $(d^a,d^d)$ are forecast targets.\\
$\mathcal H_{t_0},M_{\mathrm{obs}}$ & Historical information set (state history, available auxiliary observations, and graph) and binary valid-target mask.\\
$Y^d_{1:H},\widehat Y^d_{1:H}$ & Observed and predicted arrival/departure delay sequences for $h=1,\ldots,H$.\\
$\mathcal F_\theta,F^P_{\theta_{\mathrm{dyn}}}$ & Complete forecast mapping and structured state-derivative function, respectively.\\
$D,\bm v$ & Diffusion coefficient/tensor and transport velocity in the continuous motivation.\\
$G_D,G_{OD},G_{DO}$ & Distance and forward/reverse route topologies from $A_{\mathrm{dist}},A_{OD},A_{DO}$.\\
$\omega_D,\omega_{OD},\omega_{DO}$ & Edge weights in the motivating graph discretizations; $G_D,G_{OD},G_{DO}$ denote the corresponding topology and direction.\\
$\widetilde L_D,\widetilde L_G,\Theta_k^D,\Theta_k^A$ & Scaled, normalized distance and route Laplacians, and degree-$k$ channel matrices for geographic and route filters.\\
$\theta_D,\theta_A,\theta_R,\theta_O$ & Learned diffusion, transport, reaction, and open-system parameter sets, collected in $\theta_{\mathrm{dyn}}$.\\
$W_{t_0},\bm w_{i,t_0},\boldsymbol{\xi}_i$ & Network weather, airport-specific weather, and local reaction input.\\
$\beta(u),\beta_{\min}$ & Node- and channel-specific coefficient in $\mathcal O(X,\beta)=\beta\odot X$, and its lower bound.\\
$Z^P_h,Z^D_h,Z^F_h$ & Structured, data-driven, and fused latent representations at forecast step $h$.\\
$f_{\mathrm{enc},\theta_E},f_{\mathrm{hor},\theta_H}$ & PST history encoder and horizon map with cross-airport attention and shared prediction head.\\
$\ell_p,s_p$ & Patch length and stride, in observation steps.\\
$\Delta z^r_{bih}$ & First difference $z^r_{bih}-z^r_{bi,h-1}$ for branch $r\in\{P,D\}$ and $h=2,\ldots,H$.\\
$\mathcal L,\mathcal L_{\mathrm{pred}},\mathcal L_{\mathrm{align}},\mathcal L_{\mathrm{ps}}$ & Total, prediction, three-component alignment, and patch structural losses.\\
$\mathcal{P}=\{P,D\}$ & Players in branch-level Shapley analysis: structured and data-driven branches.\\
$v(S),\phi_P,\phi_D$ & Coalition value and structured/data branch Shapley values.\\
$K_{\mathrm{MC}},\operatorname{RV}(z)$ & Number of dropout draws and relative perturbation variance.\\
$N_{\mathrm{ext}},\Delta e(S)$ & Extreme-delay case count and mean error reduction relative to a zero forecast.\\
\bottomrule
\end{tabularx}
\end{table}

\subsection{Continuity and diffusion--transport equations}
The continuity equation balances local accumulation and transport across a spatial boundary. The diffusion and directed-transport terms in Equation~\eqref{eq:general-rad} describe spatial exchange and directed movement, motivating graph operators for irregular networks \citep{airphynet,tian2025air}.

\subsection{Graph weights and Chebyshev approximation}
Illustrative distance and route weights are
\begin{align}
  \omega_D[i,j]&=\frac{1}{(A_{\mathrm{dist}})_{ij}},\label{eq:supp-gdiff}\\
  \omega_{OD}[i,j]&=\frac{(A_{OD})_{ij}}{(A_{\mathrm{dist}})_{ij}},
  \label{eq:supp-gadv}
\end{align}
where $A_{\mathrm{dist}}$ is the symmetric airport distance matrix and $A_{OD}$ the forward route matrix. The reverse matrix $A_{DO}=A_{OD}^{\top}$ gives $\omega_{DO}[i,j]=\omega_{OD}[j,i]$. Distances in these ratios are positive on the edges considered. On the distance topology, the polynomial part of the geographic filter is
\begin{equation}
  \mathcal C_D(X;G_D)=\sum_{k=0}^{K_D-1}T_k(\widetilde L_D)X\Theta_k^D.
  \label{eq:supp-cheb}
\end{equation}
Here $\widetilde L_D$ is the rescaled normalized Laplacian, $\Theta_k^D$ a learned $4\times4$ channel matrix, and $K_D$ the term count (maximum degree $K_D-1$; Table~\ref{tab:supp-config}). The recurrence is $T_0(\widetilde L)=I_N$, $T_1(\widetilde L)=\widetilde L$, and $T_k(\widetilde L)=2\widetilde L T_{k-1}(\widetilde L)-T_{k-2}(\widetilde L)$ for $k\ge2$.

\subsection{Motivating discretizations of diffusion and transport}
For node $i$ with neighbor set $\mathcal N(i)$, an illustrative discretization of diffusion is
\begin{equation}
  \mathcal D_i^{\mathrm{mot}}(X)
  =\sum_{j\in\mathcal{N}(i)}\omega_D[i,j](X_j-X_i),
  \label{eq:supp-discrete-diff}
\end{equation}
and equal forward/reverse exchange over neighbors connected by a route in either direction gives
\begin{equation}
  \mathcal A_i^{\mathrm{mot}}(X)=\sum_{j\in\mathcal N_{\leftrightarrow}(i)}
  \frac{\omega_{OD}[i,j]+\omega_{DO}[i,j]}{2}(X_j-X_i).
  \label{eq:supp-discrete-adv}
\end{equation}
Here $\mathcal N_{\leftrightarrow}(i)$ is the bidirectional route neighborhood, with zero weight for an absent route. The illustrative average is symmetric. The learned bidirectional route-topology transport in Equation~\eqref{eq:transport} applies a shared $K_A$-term filter with channel matrices $\Theta_k^A$ to the binary forward and reverse route topologies separately, using symmetric degree normalization for each, then averages the outputs. Geographic diffusion uses a separate proximity graph and filter.

\subsection{Reaction, open-system correction, and ODE map}
At airport $i$, the shared four-output reaction $\mathcal R_i$ combines the local flows and delays, the product of arrival and departure delay, and the airport-specific weather $\bm w_{i,t_0}$ from $W_{t_0}$ (Equation~\eqref{eq:reaction}). The elementwise open-system correction $\beta(u)\odot X$ has coefficient lower bound $\beta_{\min}$ in each channel (Equation~\eqref{eq:open-correction}). Together with diffusion and route-topology transport, these terms define the vector field $F^P_{\theta_{\mathrm{dyn}}}$, where $\theta_{\mathrm{dyn}}=\{\theta_D,\theta_A,\theta_R,\theta_O\}$ (Equation~\eqref{eq:unified_dynamics}).

Starting at $\widetilde X(0)=X_{t_0}$, integration samples the trajectory at $u_h=h/(H+1)$ for $h=0,\ldots,H$. Dimensionless $u_h$ represents step $h$, $h\Delta t$ after the forecast origin. The gated recurrent unit (GRU) with parameters $\theta_P$ encodes the sequence $\widetilde X_{1:H}=[\widetilde X(u_1),\dots,\widetilde X(u_H)]$ as the structured representation $Z^P_{1:H}$ (Equation~\eqref{eq:physics-branch}).

\subsection{Alignment and patch structural losses}\label{sec:supp-alignment-losses}
Equations~\eqref{eq:alignment-probability} and~\eqref{eq:align} define the temporal matching probabilities and three terms of the alignment loss. Figure~\ref{fig:alignment} illustrates adjacent within-branch state pairs, same-step cross-branch states, and same-step cross-branch first differences.

For forecast-time target/prediction patches $(y_m,\widehat y_m)$ with at least three observed entries,
\begin{equation}
\mathcal L_{\mathrm{ps}}=\mathbb E_{\mathrm{patch}}\!\left[
|\mu(y_m)-\mu(\widehat y_m)|+
D_{\mathrm{KL}}\!\left(\operatorname{softmax}(y_m)\middle\|\operatorname{softmax}(\widehat y_m)\right)\right].
\label{eq:supp-patch-loss}
\end{equation}
Within patches, means $\mu$ and softmax use observed entries; $D_{\mathrm{KL}}$ denotes Kullback--Leibler divergence, and $\mathbb E_{\mathrm{patch}}$ averages valid pairs. For each training batch, $M_{\mathrm{obs}}$ selects valid delay targets $\Omega_{\mathrm{train}}$, giving
\begin{equation}
\mathcal L_{\mathrm{pred}}=\frac{1}{|\Omega_{\mathrm{train}}|}\sum_{j\in\Omega_{\mathrm{train}}}|\widehat Y^d_j-Y^d_j|.
\label{eq:supp-pred-loss}
\end{equation}
Equation~\eqref{eq:total-loss} combines these scalar losses through nonnegative weights $\lambda_{\mathrm{align}}$ and $\lambda_{\mathrm{ps}}$.

\subsection{Temporal scale coherence}\label{sec:supp-scale-coherence}
\paragraph{Proof of Proposition~\ref{prop:temporal-scale-coherence} (parts a and b).}
Retain the proposition's nonzero and linear-independence assumptions,
allowing arbitrary directional errors. Define
\[
\begin{aligned}
\alpha_h&=\frac{\|z_h^D\|}{\|z_h^P\|},&
e_h&=z_h^D-\alpha_hz_h^P,\\
\gamma_h&=\frac{\|\Delta z_h^D\|}{\|\Delta z_h^P\|},&
f_h&=\Delta z_h^D-\gamma_h\Delta z_h^P.
\end{aligned}
\]
Vector norms are Euclidean. Let $Q_h$ project orthogonally onto the
subspace orthogonal to $\Delta z_h^P$, and let
$\kappa_h=\|Q_hz_{h-1}^P\|>0$; positivity follows from the assumed linear
independence. Subtracting consecutive states gives
\[
f_h-e_h+e_{h-1}
=(\alpha_h-\alpha_{h-1})z_{h-1}^P
+(\alpha_h-\gamma_h)\Delta z_h^P.
\]
Applying $Q_h$, using $Q_h\Delta z_h^P=0$ and the nonexpansiveness of orthogonal projection, yields
\begin{equation}\label{eq:compact-scale-drift}
|\alpha_h-\alpha_{h-1}|
\le\frac{\|f_h\|+\|e_h\|+\|e_{h-1}\|}{\kappa_h},
\qquad h=2,\ldots,H.
\end{equation}
Exact directional correspondence makes $e_h=f_h=0$, so induction gives
$\alpha_h=\alpha_1>0$ and $z_h^D=\alpha_1z_h^P$ for every $h$.
Conversely, a common positive scale also scales every first difference,
preserving both directions. This proves part~(a).

For approximate correspondence, Equation~\eqref{eq:compact-scale-drift}
quantifies the remaining scale variation. In particular,
$\|e_h\|=\|z_h^D\|\sqrt{2[1-\cos(z_h^D,z_h^P)]}$, with the analogous
identity for $f_h$ using first differences. Thus the bound uses the
same cosine scores as the alignment objective and yields the bound in part~(b). Bounded representation
norms and a positive lower bound on $\kappa_h$ make smaller directional
errors yield a smaller scale-variation bound. State-based cosine matching
is invariant under arbitrary positive stepwise scalings, while the
first-difference correspondence couples these scales through the identity
above. The common positive scale remains free.

\section{Experimental Settings}
\label{sec:supp-protocol}

Table~\ref{tab:supp-config} gives the configurations, where $d_{\mathrm{model}}$ and $d_{\mathrm{ff}}$ denote Transformer embedding and feedforward widths. Standardization uses training-split statistics, and evaluation applies the valid-target mask $M_{\mathrm{obs}}$.

\begin{table}[htbp]
\centering
\caption{China and U.S. configuration settings.}
\label{tab:supp-config}
\scriptsize
\renewcommand{\arraystretch}{1.05}
\begin{tabularx}{\textwidth}{@{}>{\raggedright\arraybackslash}p{0.22\textwidth}XX@{}}
\toprule
Setting & China & U.S.\\
\midrule
Network and interval & 50 airports; 30-minute (0.5-hour) sampling interval & 70 airports; 30-minute (0.5-hour) sampling interval\\
History and forecast steps & $L=36$, $H=12$ steps & $L=12$, $H=12$ steps\\
Inputs and target & Four flow and delay channels plus weather; delay target has two channels & Same channel roles\\
Chronological split and batch & 70/10/20; batch size 32 & 70/10/20; batch size 32\\
PST branch & $\ell_p=4$, $s_p=2$, $d_{\mathrm{model}}=64$, 2 layers, 4 heads, $d_{\mathrm{ff}}=128$ & $\ell_p=4$, $s_p=2$, $d_{\mathrm{model}}=128$, 3 layers, 8 heads, $d_{\mathrm{ff}}=256$\\
Optimization & Adam, initial learning rate $10^{-3}$, 50 epochs, early-stopping patience 10 & Same\\
Chebyshev terms & $K_D=3$, $K_A=3$ & Same\\
Open-system lower bound & $\beta_{\min}=-1$ & Same\\
Fusion temporal aggregation & Long short-term memory (LSTM), 2 layers & Same\\
ODE integration & Dormand--Prince; absolute/relative tolerance $10^{-3}$, adjoint off & Same\\
\bottomrule
\end{tabularx}
\end{table}

\paragraph{Evaluation metrics.}
For valid delay targets $\Omega$ in each evaluation task, let $n=|\Omega|$ and
$\bar y_\Omega=n^{-1}\sum_{i\in\Omega}y_i$. We report
\begin{equation}
\begin{aligned}
 \operatorname{MAE}&=\frac{1}{n}\sum_{i\in\Omega}|y_i-\widehat y_i|,
 &\operatorname{RMSE}&=\sqrt{\frac{1}{n}\sum_{i\in\Omega}(y_i-\widehat y_i)^2},\\
 R^2&=1-\frac{\sum_{i\in\Omega}(y_i-\widehat y_i)^2}
 {\sum_{i\in\Omega}(y_i-\bar y_{\Omega})^2}.
\end{aligned}
 \label{eq:supp-metrics}
\end{equation}
Mean absolute error (MAE), root mean squared error (RMSE), and the coefficient of determination ($R^2$) use observed values $y_i$ and predictions $\widehat y_i$. Errors are in minutes, evaluated separately for arrival and departure delay.

\section{Sensitivity and Component Analysis}
\label{sec:supp-extended-experiments}

\subsection{Parameter sensitivity}
\label{sec:supp-sensitivity}

\begin{figure}[p]
  \centering
  \begin{subfigure}[t]{0.28\textwidth}
    \centering
    \includegraphics[width=\linewidth]{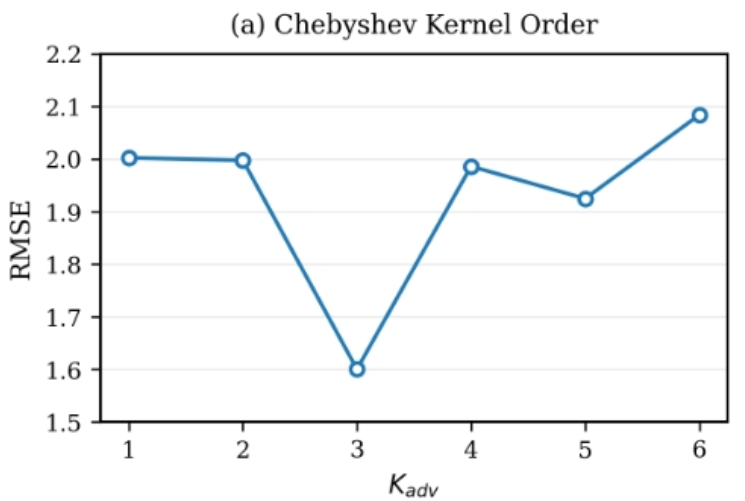}
    \phantomcaption
    \label{fig:supp-sa-kadv}
  \end{subfigure}\hfill
  \begin{subfigure}[t]{0.28\textwidth}
    \centering
    \includegraphics[width=\linewidth]{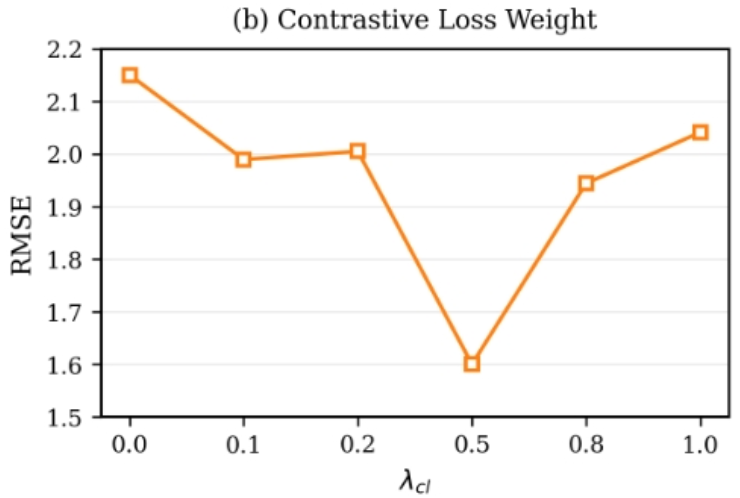}
    \phantomcaption
    \label{fig:supp-sa-lcl}
  \end{subfigure}\hfill
  \begin{subfigure}[t]{0.28\textwidth}
    \centering
    \includegraphics[width=\linewidth]{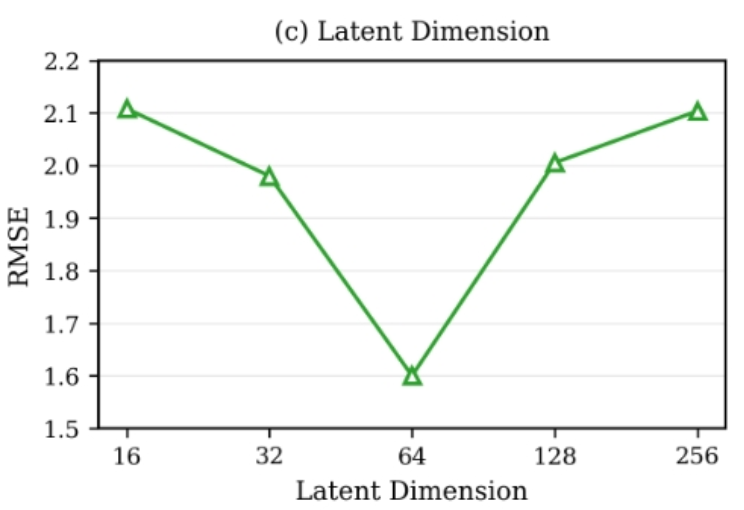}
    \phantomcaption
    \label{fig:supp-sa-latent}
  \end{subfigure}

  \vspace{1mm}
  \begin{subfigure}[t]{0.28\textwidth}
    \centering
    \includegraphics[width=\linewidth]{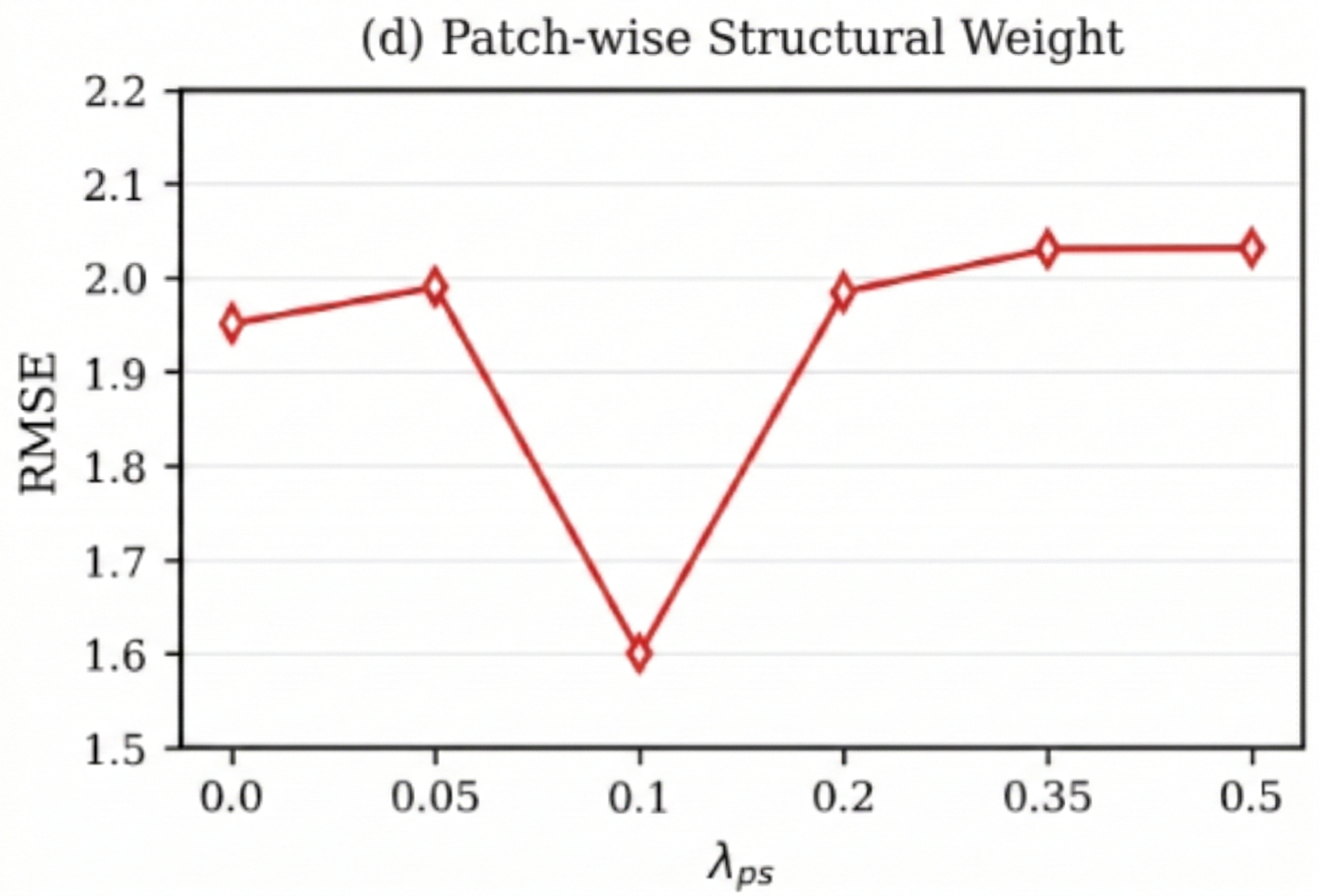}
    \phantomcaption
    \label{fig:supp-sa-lps}
  \end{subfigure}\hspace{0.04\textwidth}
  \begin{subfigure}[t]{0.28\textwidth}
    \centering
    \includegraphics[width=\linewidth]{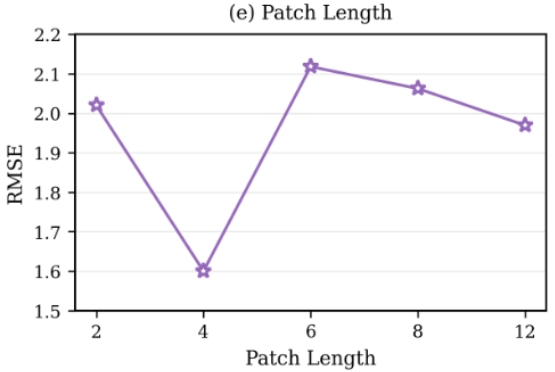}
    \phantomcaption
    \label{fig:supp-sa-patchlen}
  \end{subfigure}
  \caption{Validation RMSE sensitivity ($K_{\mathrm{adv}}$: $K_A$; $\lambda_{\mathrm{cl}}$: $\lambda_{\mathrm{align}}$).}
  \label{fig:supp-param-sensitivity}
\par\vspace{1mm}
  \includegraphics[width=0.98\textwidth]{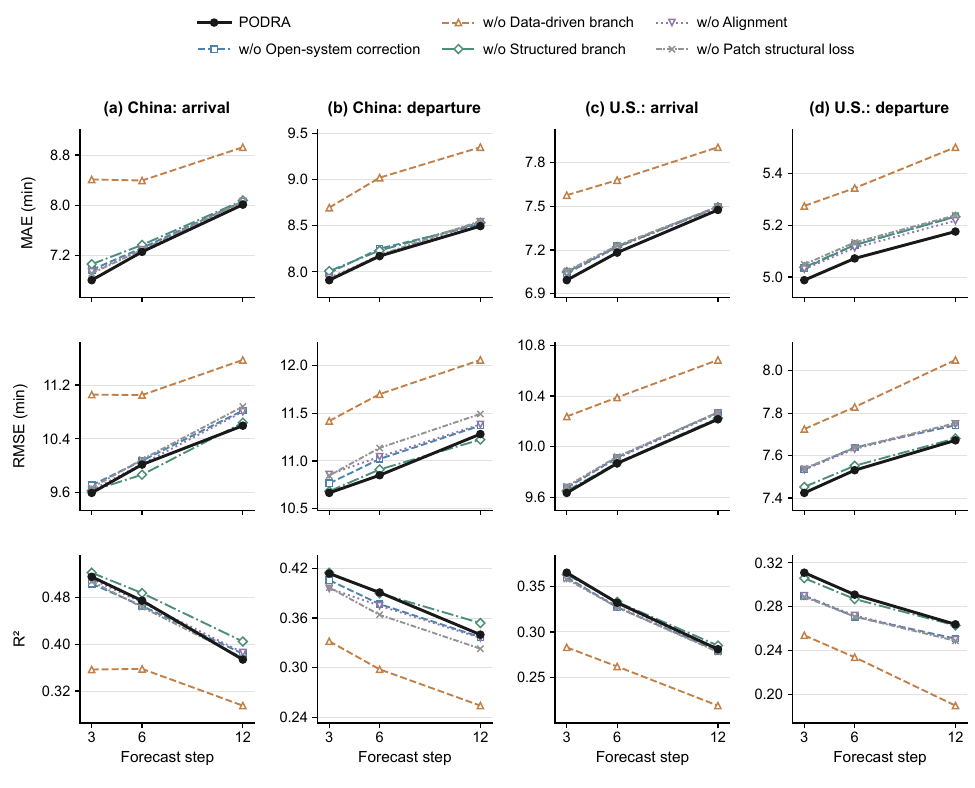}
  \caption{Component ablation by network and delay target at 3, 6, and 12 steps (1.5, 3, and 6 h). Rows show MAE/RMSE (min; lower is better) and $R^2$ (higher is better).}
  \label{fig:supp-ablation}
\end{figure}

Figure~\ref{fig:supp-param-sensitivity} varies the Chebyshev term count, alignment
weight, latent dimension, patch structural weight, and patch length
individually, holding other settings fixed. Validation RMSE favors moderate
term counts and auxiliary weights, with diminishing changes at larger latent
dimensions and patch lengths.

\subsection{Component ablation}
\label{sec:supp-ablation}
Figure~\ref{fig:supp-ablation} compares removal of either branch, the open-system correction, alignment, or the patch structural loss within the ablation series. Removing the data-driven branch causes the largest error increase in both networks. Relative to the full-model reference in Table~\ref{tab:china-results}, removing the structured branch for six-step China arrivals reduces RMSE from 10.039 to 9.865 minutes but raises MAE from 7.225 to 7.372 minutes. The continuous-time branch lowers arrival MAE across the three China horizons, consistent with the model's $\ell_1$ prediction objective. RMSE weights large residuals quadratically, so its ranking can differ even when average absolute error improves.

\section{Multilevel Interpretability: Definitions and Extended Diagnostics}
\label{sec:supp-attribution}
This section defines canonical correlation analysis (CCA) and Shapley analysis and adds Monte Carlo stability and gate diagnostics; component ablations appear in Section~\ref{sec:supp-ablation}.

\subsection{Representation agreement and stability}
\label{sec:supp-alignment-diagnostics}

\subsubsection{Canonical correlation analysis}
\label{subsec:supp-cca}
For each sample, CCA pools the structured and data-driven latent observations
over airports and forecast steps into $U$ and $V$. The $k$th correlation is
\begin{equation}
  \rho_k=\max_{a_k,b_k}\operatorname{corr}(Ua_k,Vb_k),
  \label{eq:supp-cca}
\end{equation}
where $a_k,b_k$ are projection vectors and $\operatorname{corr}$ denotes correlation, with projected variates uncorrelated with preceding variates of the same
branch. Figure~\ref{fig:main-cca} shows the 16 largest correlations
averaged across samples, by dataset and alignment setting.

\subsubsection{Monte Carlo stability}
\label{subsec:supp-mc}
With dropout $0.1$ and $K_{\mathrm{MC}}=100$ realizations on a random 10\% of test batches, the relative variance of latent coordinate $z$ is
\begin{equation}
 \operatorname{RV}(z)=\frac{\sum_{j=1}^{K_{\mathrm{MC}}}(z^{(j)}-\bar z)^2}
 {\sum_{j=1}^{K_{\mathrm{MC}}}(z^{(j)})^2},
 \qquad \bar z=K_{\mathrm{MC}}^{-1}\sum_{j=1}^{K_{\mathrm{MC}}}z^{(j)}.
 \label{eq:supp-mc-variance}
\end{equation}
Within each batch, $\operatorname{RV}(z)$ is averaged over samples, airports, and coordinates. At each step, $\mu_r$ and $\sigma_r$ are the mean and standard deviation of those batch averages. Fused states follow temporal aggregation, and a coordinate with zero energy receives a variance score of zero.

\begin{figure}[tbp]
  \centering
  \begin{subfigure}[t]{0.47\textwidth}
    \centering
    \includegraphics[width=\linewidth]{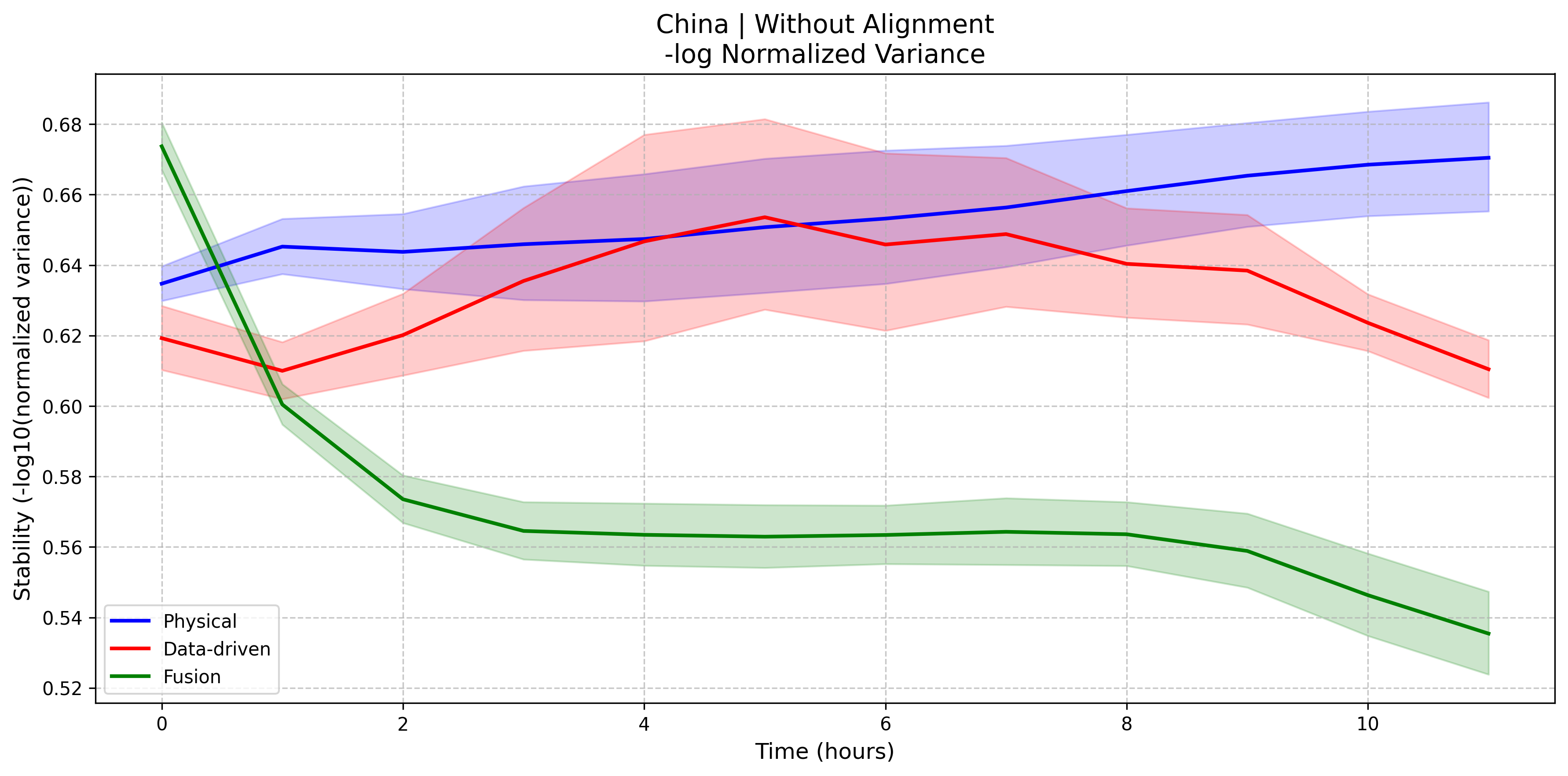}
    \caption{China, without alignment}
  \end{subfigure}\hfill
  \begin{subfigure}[t]{0.47\textwidth}
    \centering
    \includegraphics[width=\linewidth]{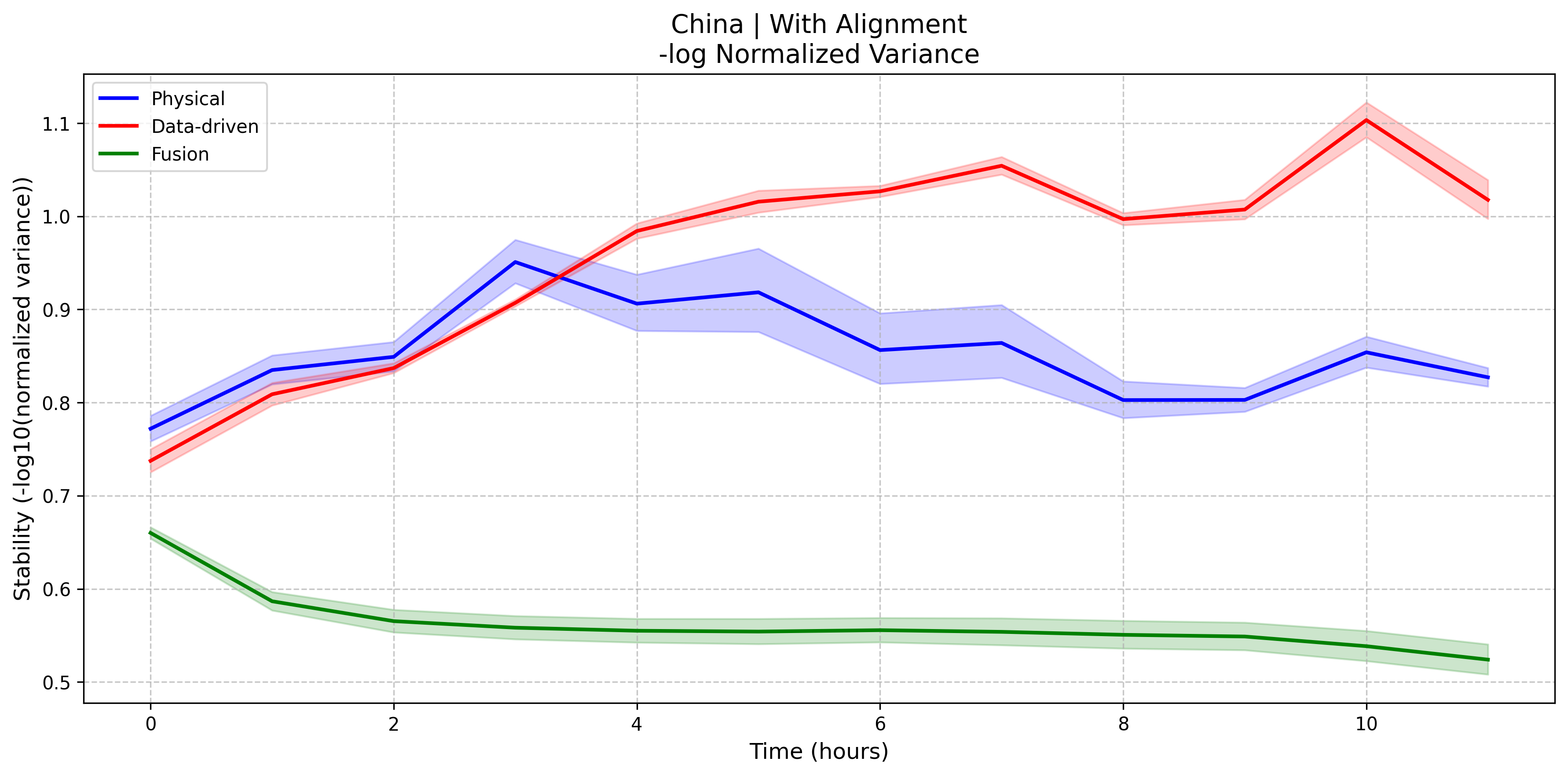}
    \caption{China, with alignment}
  \end{subfigure}

  \vspace{2mm}
  \begin{subfigure}[t]{0.47\textwidth}
    \centering
    \includegraphics[width=\linewidth]{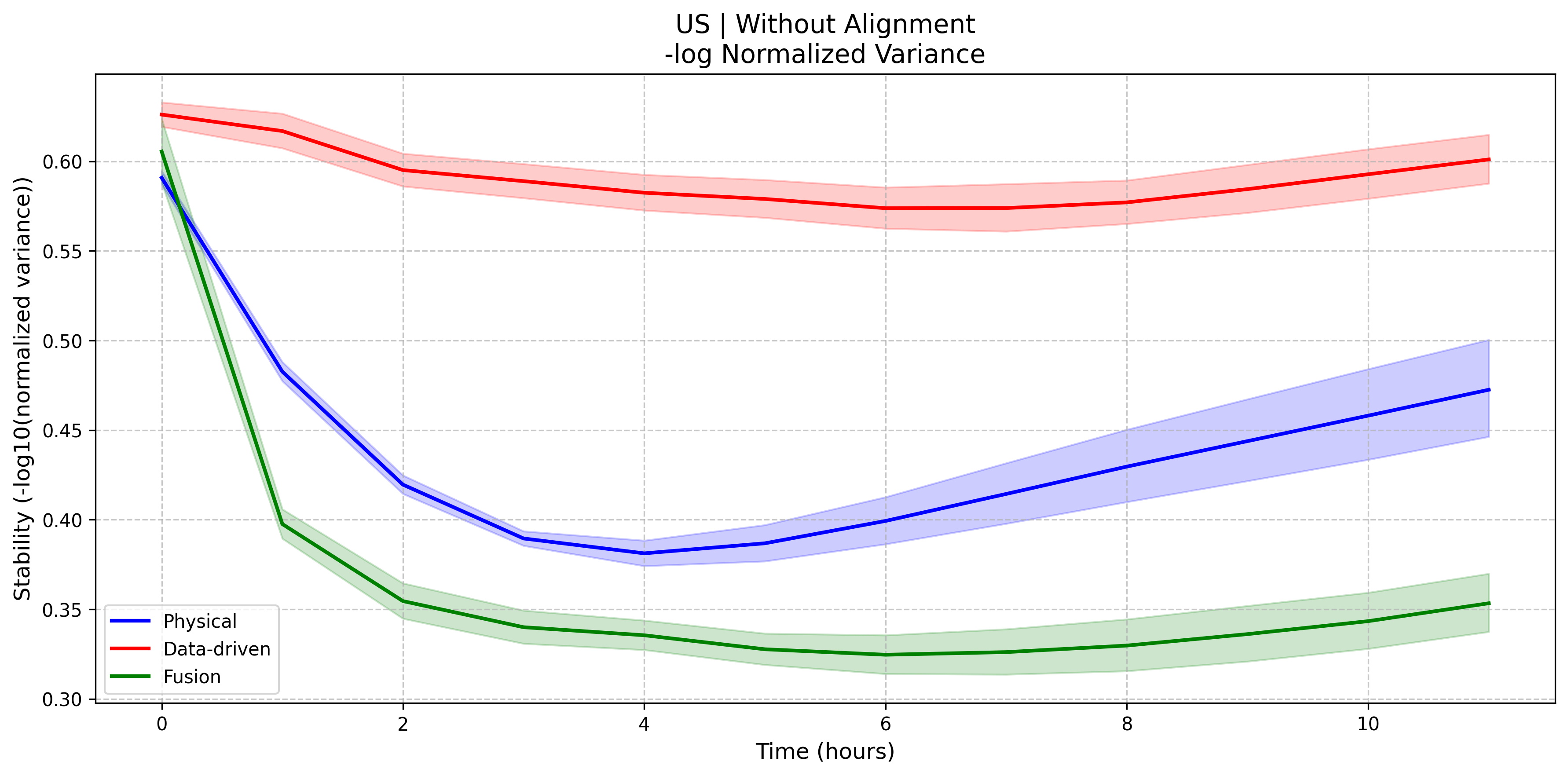}
    \caption{U.S., without alignment}
  \end{subfigure}\hfill
  \begin{subfigure}[t]{0.47\textwidth}
    \centering
    \includegraphics[width=\linewidth]{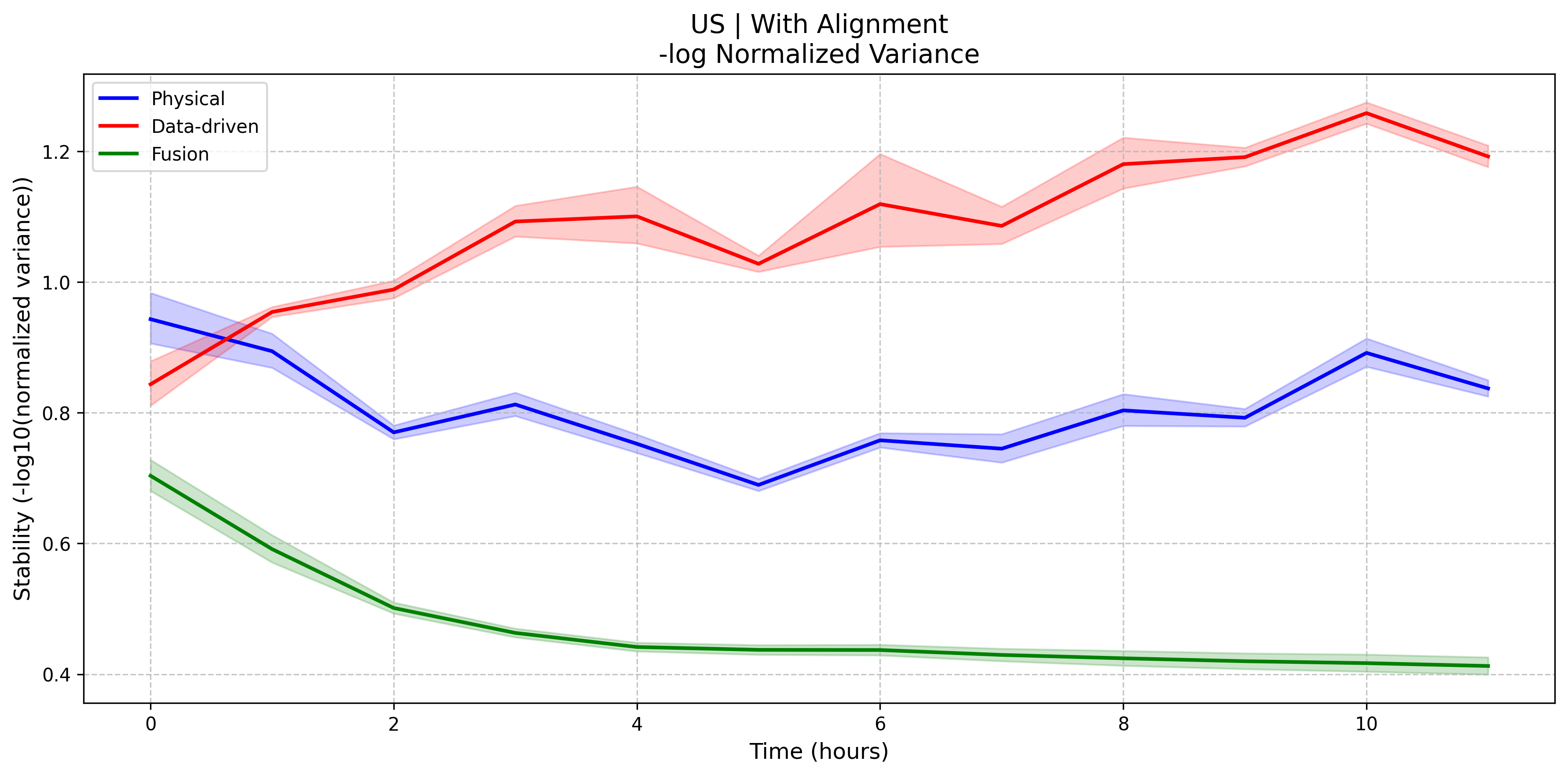}
    \caption{U.S., with alignment}
  \end{subfigure}
  \caption{Latent representation stability across the 12 forecast steps (indexed 0--11, 0.5--6 h). Higher $-\log_{10}\mu_r$ indicates lower relative perturbation variance $\operatorname{RV}(z)$. Shaded bands show $\mu_r\pm\sigma_r$ after applying a positive numerical floor and the same logarithmic transformation.}
  \label{fig:supp-mc-panels}
\end{figure}

Alignment increases individual-branch stability scores; fused states change
less across settings (Figure~\ref{fig:supp-mc-panels}).

\subsection{Dynamic gate diagnostics}
\label{subsec:supp-gate}
\begin{figure}[!htbp]
  \centering
  \begin{subfigure}[t]{0.47\textwidth}
    \centering
    \includegraphics[width=\linewidth]{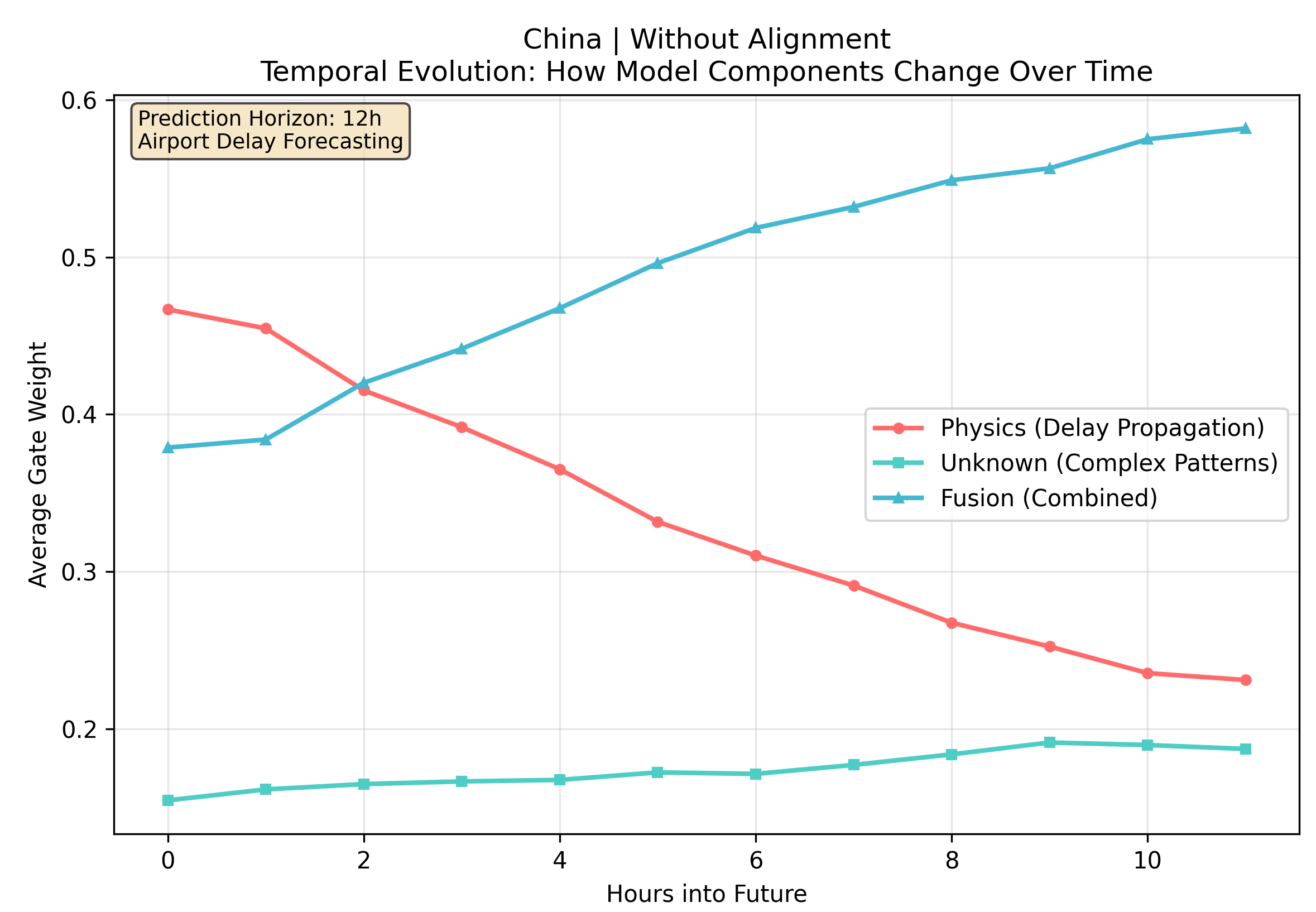}
    \caption{China, without alignment}
  \end{subfigure}\hfill
  \begin{subfigure}[t]{0.47\textwidth}
    \centering
    \includegraphics[width=\linewidth]{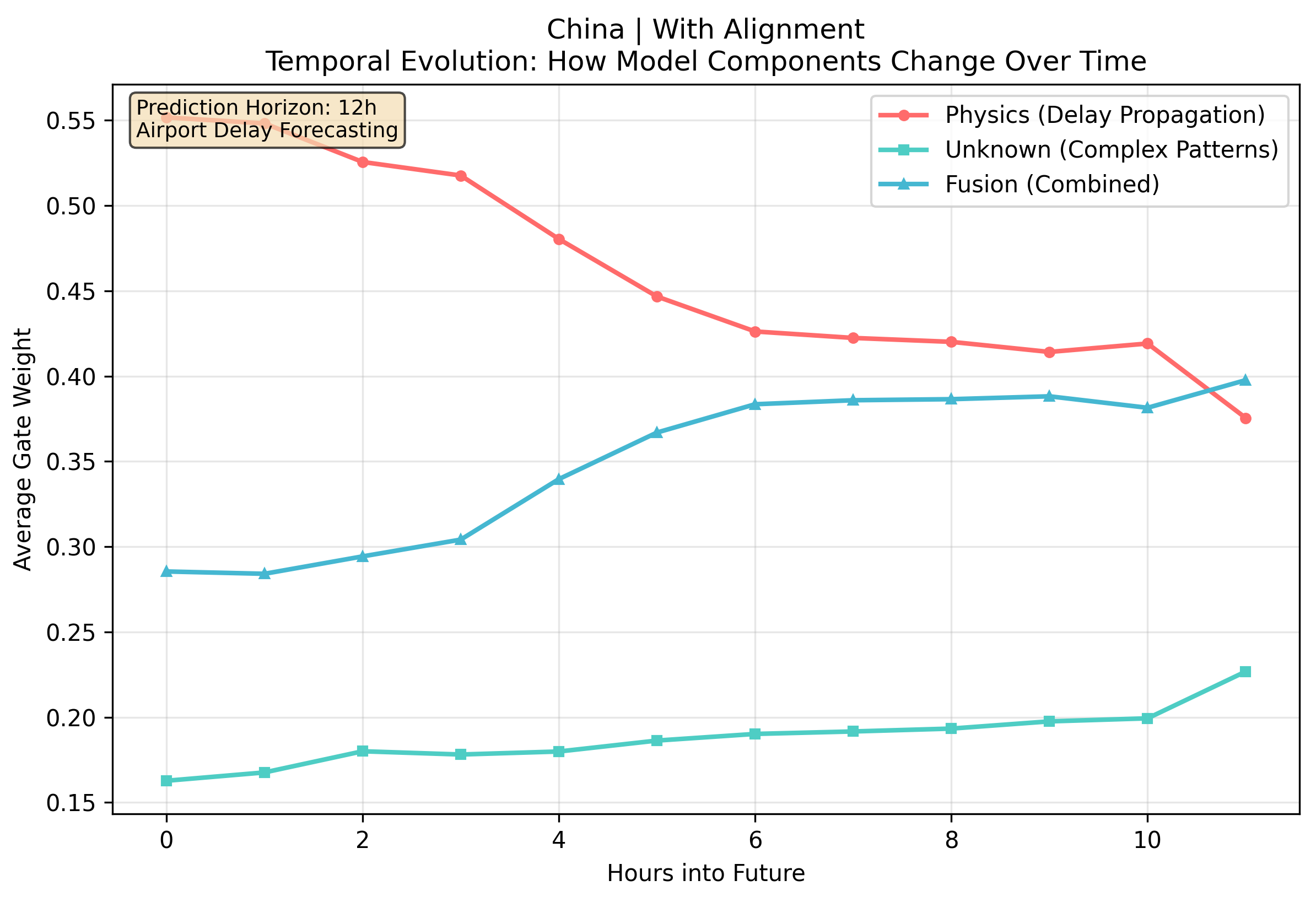}
    \caption{China, with alignment}
  \end{subfigure}

  \vspace{2mm}
  \begin{subfigure}[t]{0.47\textwidth}
    \centering
    \includegraphics[width=\linewidth]{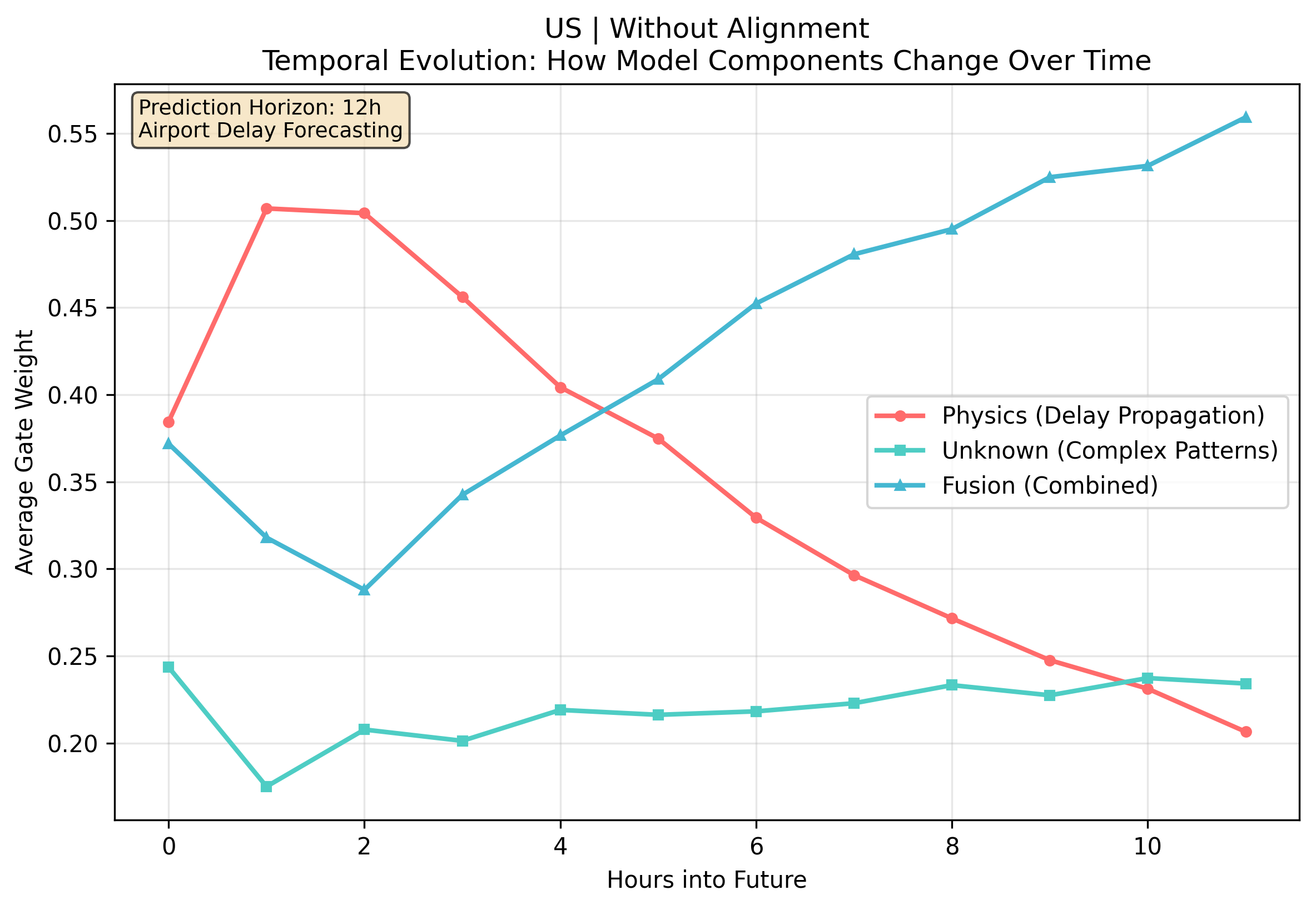}
    \caption{U.S., without alignment}
  \end{subfigure}\hfill
  \begin{subfigure}[t]{0.47\textwidth}
    \centering
    \includegraphics[width=\linewidth]{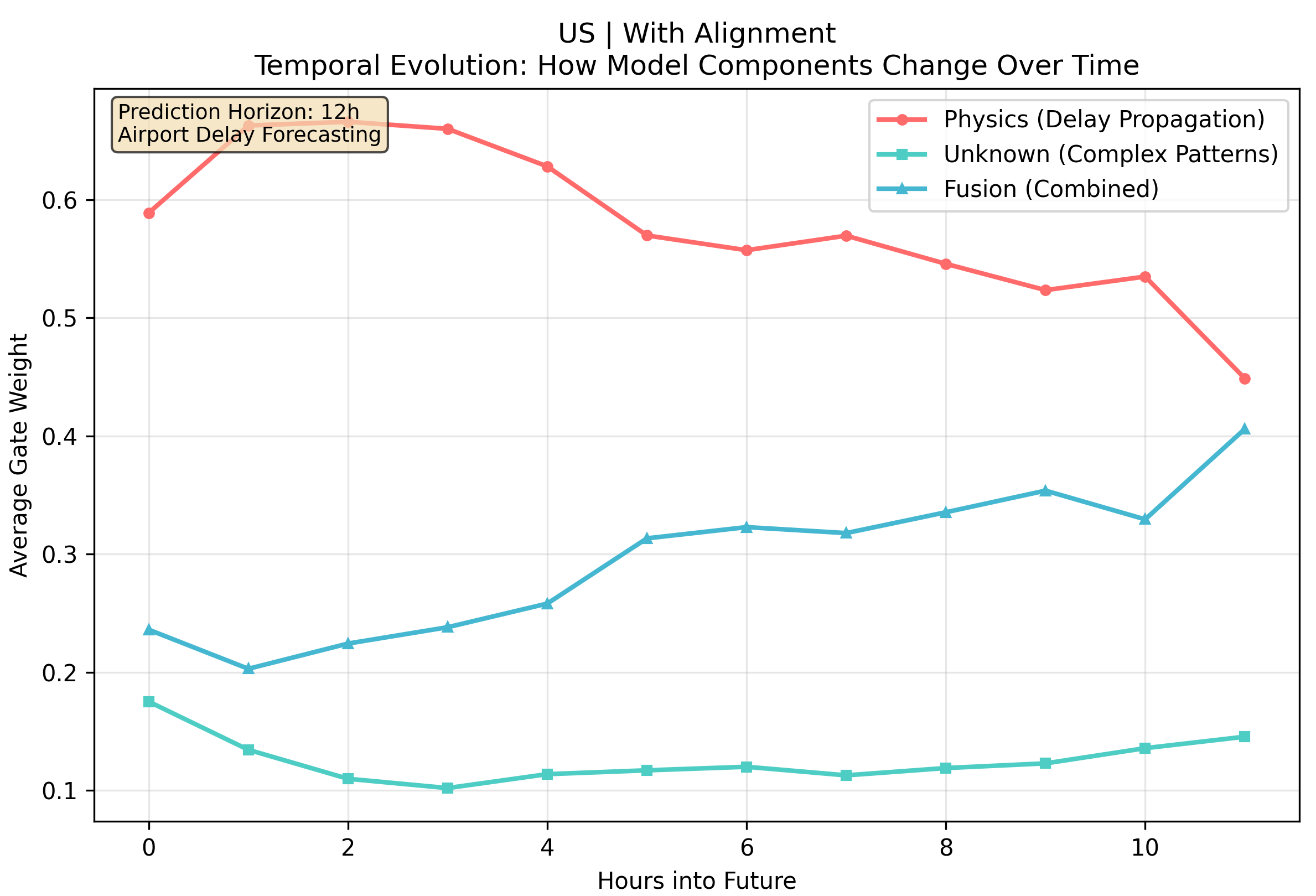}
    \caption{U.S., with alignment}
  \end{subfigure}
  \caption{Evolution of dynamic gate weights across the 12 forecast steps (indexed 0--11, 0.5--6 h) for the structured (Physics), data-driven (Unknown), and mixed (Fusion) paths.}
  \label{fig:supp-gate-panels}
\end{figure}

Figure~\ref{fig:supp-gate-panels} shows allocation among the structured,
data-driven, and mixed paths. Structured weights tend to decline with forecast
step as mixed-path weights rise; data-driven weights remain comparatively
stable. Alignment retains greater structured weight at longer horizons.

\subsection{Global and local Shapley analysis}
\label{subsec:supp-shapley}
For branches $\mathcal P=\{P,D\}$, coalition $S\subseteq\mathcal P$, and its value $v(S)$, the Shapley
contribution is \citep{lundberg2017unified,rozemberczki2022shapley}
\begin{equation}
  \phi_i(v)=\sum_{S\subseteq \mathcal P\setminus\{i\}}
  \frac{|S|!(|\mathcal P|-|S|-1)!}{|\mathcal P|!}
  \left[v(S\cup\{i\})-v(S)\right].
  \label{eq:supp-shapley}
\end{equation}
Global values use mutual information for the two arrival/departure delay
channels:
\begin{equation}
  v_{\mathrm{global}}(S)=I(\widehat Y^d_S;Y^d)
  =\mathbb E\!\left[\log\frac{p(\widehat Y^d_S,Y^d)}
  {p(\widehat Y^d_S)p(Y^d)}\right].
  \label{eq:supp-mutual-info}
\end{equation}
Here $p$ denotes the joint or marginal probability density and the expectation uses the joint distribution. Nonempty coalitions predict
\begin{equation}
 \widehat Y^d_S=\operatorname{Decoder}\!\left(
 \operatorname{Fusion}(\mathbf{1}_{P\in S}Z^P,
                       \mathbf{1}_{D\in S}Z^D)\right).
 \label{eq:supp-coalition-output}
\end{equation}
Here $\mathbf1$ is an indicator; fusion includes the trained gate and temporal aggregation (Equation~\eqref{eq:fusion-decoder}). The empty coalition predicts zero, giving $v_{\mathrm{global}}(\emptyset)=0$. Interaction measures joint value beyond summed standalone gains; Table~\ref{tab:main-shapley}(a) normalizes it by joint mutual information:
\begin{equation}
 I_{\mathrm{int}}(v)=v(\mathcal P)-v(\{P\})-v(\{D\})+v(\emptyset),\qquad
 I_{\mathrm{norm}}^{\mathrm{global}}=
 \frac{I_{\mathrm{int}}(v_{\mathrm{global}})}{v_{\mathrm{global}}(\mathcal P)}.
 \label{eq:supp-interaction}
\end{equation}
For either criterion, branch shares are $100\phi_i/(\phi_P+\phi_D)$.

The local game uses negative MAE over valid targets in $N_{\mathrm{ext}}$ extreme-delay cases at or above the 75th percentile. Casewise Shapley values $\phi_i^{(n)}$ follow Equation~\eqref{eq:supp-shapley}; their mean is
\begin{equation}
\begin{aligned}
 v_{\mathrm{local}}^{(n)}(S)&=-\operatorname{MAE}(\widehat y^{d(n)}_S,y^{d(n)}),
 &\Phi_i^{\mathrm{local}}&=\frac1{N_{\mathrm{ext}}}\sum_{n=1}^{N_{\mathrm{ext}}}\phi_i^{(n)}.
\end{aligned}
 \label{eq:supp-local-shapley}
\end{equation}
Across cases, $\phi_i^{(n)}$ has standard deviation $\sigma_i$; Table~\ref{tab:main-shapley}(b) summarizes the resulting branch shares and casewise mean $\pm$ SD of normalized interaction.
Subtracting the empty-coalition value gives the error reduction relative to the zero prediction,
$\Delta e^{(n)}(S)=v_{\mathrm{local}}^{(n)}(S)-v_{\mathrm{local}}^{(n)}(\emptyset)
=\operatorname{MAE}(0,y^{d(n)})-\operatorname{MAE}(\widehat y^{d(n)}_S,y^{d(n)})$.
Let $\Delta e(S)$ be its mean over the $N_{\mathrm{ext}}$ cases. With $\Delta e(\emptyset)=0$, the local interaction is
$I_{\mathrm{int}}(\Delta e)=\Delta e(\mathcal P)-\Delta e(\{P\})-\Delta e(\{D\})$.
Table~\ref{tab:main-shapley}(b) normalizes by the sum of the two standalone reductions, giving
\begin{equation}
 I_{\mathrm{norm}}^{\mathrm{local}}=\frac{I_{\mathrm{int}}(\Delta e)}{\Delta e(\{P\})+\Delta e(\{D\})},\quad
 E_{\mathrm{rel}}=\frac{100\,\Delta e(\mathcal P)}{\Delta e(\{P\})+\Delta e(\{D\})}
 =100\bigl(1+I_{\mathrm{norm}}^{\mathrm{local}}\bigr).
 \label{eq:supp-local-efficiency}
\end{equation}

\section{Open-system case study}\label{sec:supp-case-studies}\label{subsec:supp-open-response}
\begin{figure}[H]
    \centering
    \begin{minipage}[t]{0.44\textwidth}
        \centering
        \includegraphics[width=\linewidth]{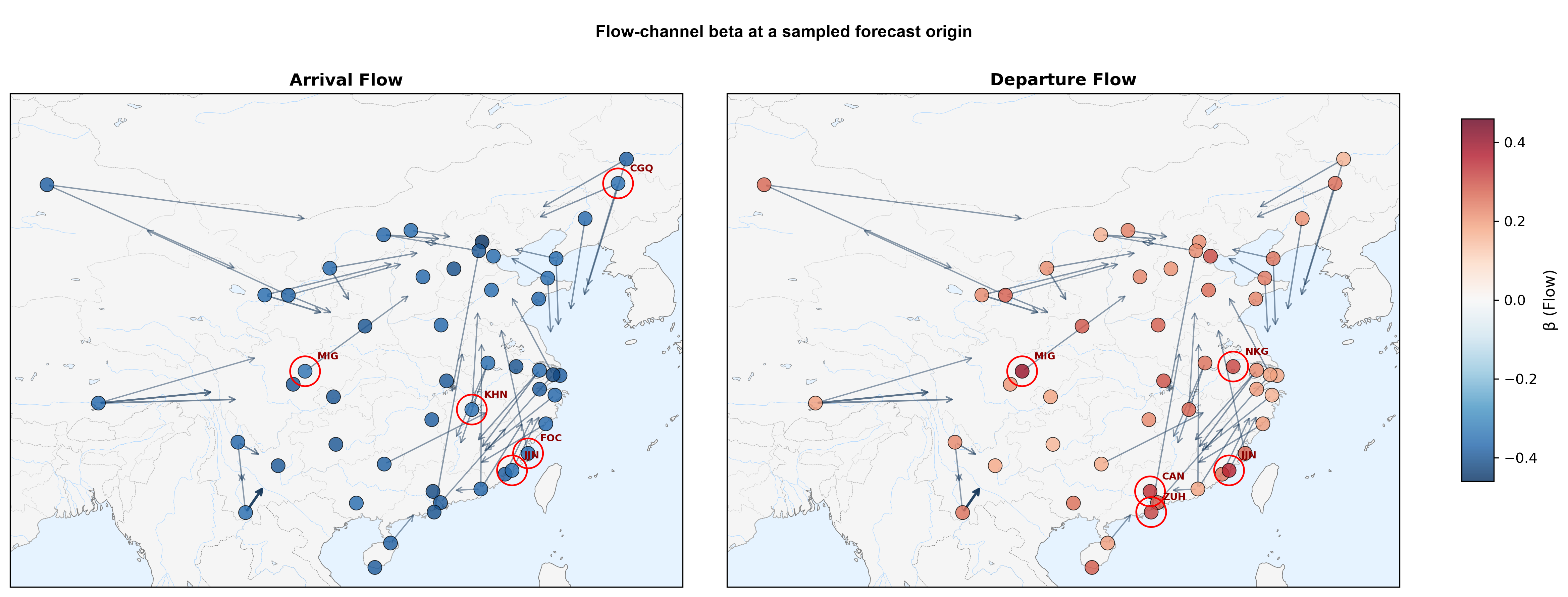}
        \smallskip\small (a) Flow-channel coefficient maps
    \end{minipage}\hfill
    \begin{minipage}[t]{0.44\textwidth}
        \centering
        \includegraphics[width=\linewidth]{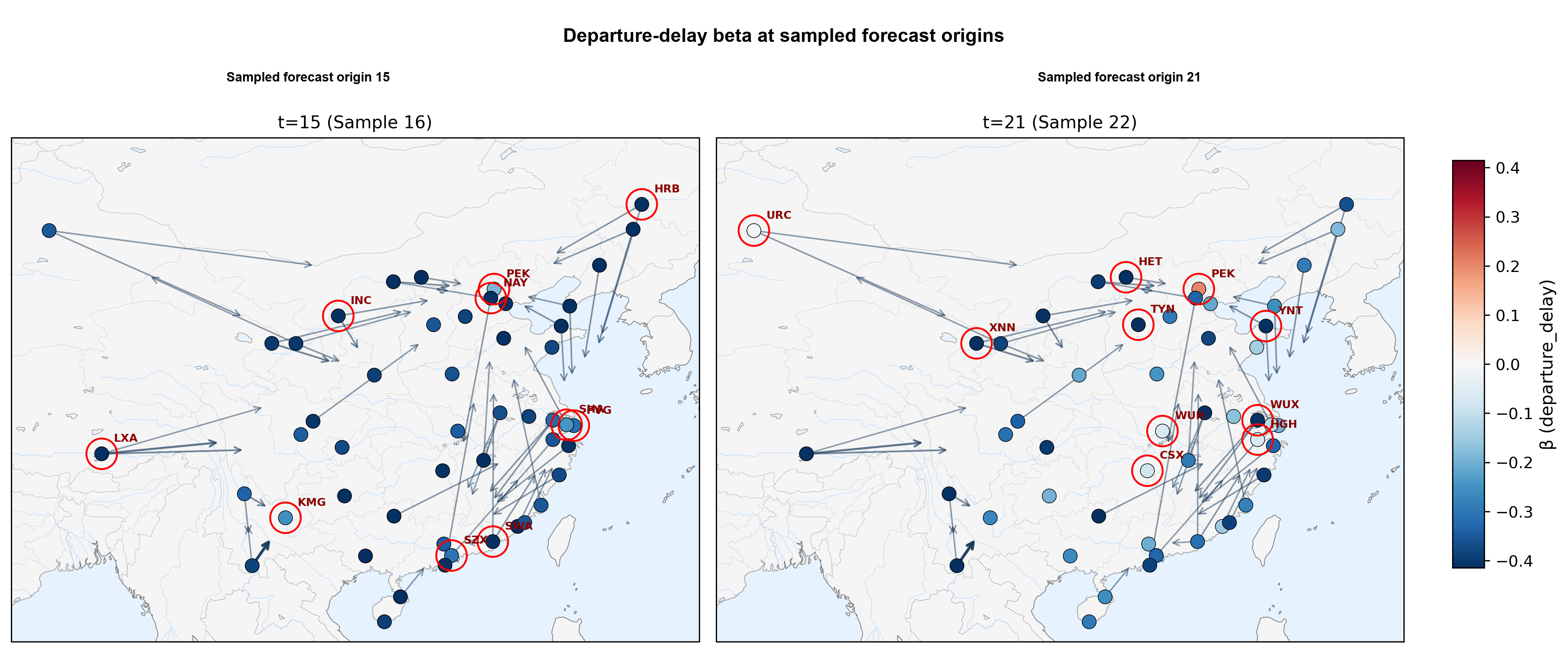}
        \smallskip\small (b) Departure-delay coefficient maps
    \end{minipage}
\caption{Open-system coefficients: red/blue denotes positive/negative $\beta$; intensity shows $|\beta|$.}
    \label{fig:supp-beta}
\end{figure}

Figure~\ref{fig:supp-beta} shows channel-specific flow coefficients and a reversal in the departure-delay coefficient at Beijing Capital Airport (PEK) across two forecast origins. In the standardized state, a negative $\beta$ makes the open-system term damp deviations toward the training mean, whereas a positive $\beta$ amplifies existing deviations. The switch from negative to positive at PEK identifies a change in the fitted boundary correction beyond the modeled geographic exchange, route transport, and local reaction.

